\documentclass[10pt,twocolumn,letterpaper]{article}

\usepackage[pagenumbers]{cvpr}
\AtBeginDocument{\urlstyle{same}}   %

\usepackage{graphicx}
\usepackage{amsmath}
\usepackage{amssymb}
\usepackage{amsfonts}
\usepackage{booktabs}
\usepackage{array}
\usepackage{enumitem}
\usepackage{float}
\usepackage[hyphens]{url}
\definecolor{cvprblue}{rgb}{0.21,0.49,0.74}
\usepackage[pagebackref,breaklinks,colorlinks,allcolors=cvprblue]{hyperref}
\hypersetup{pdftitle={PatchLocks: Strand-Based Animal Fur Reconstruction with a Geometry-Conditioned Patch Diffusion Prior},pdfauthor={Ziyue Zeng, Weijing Xie, Yiyan Wang, Hiroshi Watanabe}}
\urldef{\codeurlraw}\url{https://github.com/CCdydy/diffusion_pet}
\newcommand{\codeurl}{{\fontfamily{cmtt}\selectfont\codeurlraw}}

\newcommand{\zcan}{\mathbf{z}}
\newcommand{\R}{\mathbb{R}}
\newcommand{\win}{$^{\uparrow}$}
\newcommand{\lose}{$^{\downarrow}$}
\graphicspath{{Figures/}}

\renewcommand{\topfraction}{0.92}
\renewcommand{\bottomfraction}{0.7}
\renewcommand{\textfraction}{0.06}
\renewcommand{\floatpagefraction}{0.75}
\renewcommand{\dbltopfraction}{0.92}
\renewcommand{\dblfloatpagefraction}{0.75}
\title{PatchLocks: Strand-Based Animal Fur Reconstruction\\with a Geometry-Conditioned Patch Diffusion Prior}

\author{Ziyue Zeng$^{1}$ \quad Weijing Xie$^{1}$ \quad Yiyan Wang$^{2}$ \quad Hiroshi Watanabe$^{1}$\\
$^{1}$Waseda University \qquad $^{2}$The University of Tokyo\\
{\small\codeurl}}

\begin{document}
\maketitle

\begin{abstract}
Learned strand priors drive human hair reconstruction, but they live on a shared scalp map. Animal bodies vary too much
for one low-distortion map, and no captured strand data of fur exist, so existing multi-view methods optimize each animal
for hours under human-hair priors. \textbf{PatchLocks} instead trains its own fur prior: a patch diffusion model
conditioned on multi-view image features and the local skin geometry, trained on a synthetic fur dataset that we generate.
Patches fit a furless mesh of any topology, and the prior, sampled at every location, supplies the strand shape and
predicts the length inside the silhouette. A lightweight multi-view fit only has to set what the images observe: the flow,
the rise of the visible fur, and the length at the silhouette. A groom of $1.2$M strands takes $6.6$--$10.5$\,min on one
GPU, without per-animal training. On held-out synthetic animals with ground-truth strands, skin-geometry conditioning and
per-location sampling each lower the strand lift and shape errors, and the full pipeline roughly halves the Chamfer
distance relative to growing a single fur swatch over the whole body. On the five NeuralFur animals, our grooms are on par
with NeuralFur's in silhouette IoU and, rooted over the whole mesh, leave $14\%$ of the visible paw skin uncovered, against
$32\%$.
\end{abstract}

\section{Introduction}\label{sec:intro}
Animal characters in film and games rely on fur \emph{grooms} made of individual strands, which a renderer shades and a
physics engine simulates. Creating them by hand is slow. For \emph{human} hair, strand grooms can now be reconstructed from
multi-view captures~\cite{neuralhaircut,gaussianhaircut} and from one image~\cite{difflocks,im2haircut,unihair}, using
learned priors over complete hairstyles defined on a shared scalp map~\cite{neuralstrands,groomgen,perm}.

\begin{figure}[t]
\centering
\includegraphics[width=\columnwidth]{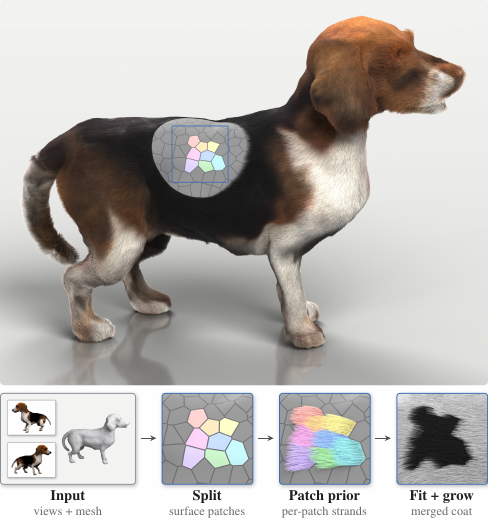}
\vspace{-15pt}
\caption{\textbf{Patch-wise fur.} Top: the beagle of the NeuralFur benchmark, reconstructed by PatchLocks ($1.2$M strands from $12$ views in $9.6$\,min on one GPU); a window of fur is removed to show the surface patches.
Bottom: one diffusion prior samples the strands of every patch (dyed per patch), and a multi-view fit with surface growth merges them into the coat (gray: the window's other fur). The blue tiles zoom into the blue box. Colors are for display only.}
\label{fig:teaser}
\vspace{-8pt}
\end{figure}

For animals, most recent work models how the coat looks rather than its strands. 3D Gaussians~\cite{3dgs} animate avatars
of dogs and other pets~\cite{gart,cho2025dogrecon,borycki2026smalpets,wu2026corgi} or coat a mesh with a thin layer for
fuzzy surfaces such as fur~\cite{frosting}; neural volumes render furry animals~\cite{artemis}. None of them yields
strands that can be groomed or simulated. Strand-level fur has been reconstructed from multi-view images by two methods.
NeuralFur~\cite{neuralfur} uses a prior trained on human hair and asks a VLM for one fur length and one growth direction
per body part; its strand lengths therefore jump at part boundaries (Sec.~\ref{sec:nfquant}). It optimizes each animal for
about $10$\,h on an A100. FurE~\cite{fure} fine-tunes a human-hair basis on each animal with human-verified part masks and
reports $52$\,min of strand optimization after one hour of preprocessing. Both borrow their prior from human hair and
optimize every animal individually.

A prior learned for fur would replace most of this optimization. For human hair, diffusion models already generate
complete strand grooms from text or one image~\cite{haar,difflocks}, but they denoise a texture on the scalp, one surface
shared by all heads. Animal bodies differ in shape, proportions, and part layout, and their reconstructed meshes share no
common topology, so no single body map with low distortion plays the role of the scalp; AnimalLift~\cite{animallift}
instead fixes a shared canonical topology and regresses guide strands on it from one image. Nor do captured strand data
of animal fur exist to train on. We build on the observation that small fur neighborhoods share their structure across
species and that their shape depends on the skin they grow from: the same coat lies differently on a flat flank, around a
thin leg, and at the root of a tail.

We therefore propose \textbf{PatchLocks}, which combines a patch diffusion prior that we train ourselves with a lightweight
multi-view fit, the only optimization that remains (Fig.~\ref{fig:teaser}). Because no captured fur strands exist, we
generate the training data: a procedural generator grows full grooms of nine coat types on random dog bodies, renders
them, and cuts them into curved surface patches with ground-truth strands. On this dataset we train a diffusion model
that, conditioned on multi-view image features and on the local skin geometry, samples the 3D strands of a patch, with a
coat head that predicts their length. A patch needs only a local frame, so the same prior covers a furless mesh of any
topology and, trained on dogs, is applied unchanged to other species. The prior already supplies what a handful of views
cannot constrain: the strand shape and the length inside the silhouette. Little is therefore left to fit: the flow, the
rise of the visible fur, and the length at the silhouette, which the fit solves in closed form and by fixed-point updates
in $30$--$62$\,s. Given a furless mesh with coarse part labels and $12$ views, a groom of $1.2$M strands takes
$6.6$--$10.5$\,min on one GPU, against the $52$\,min to $10$\,h of per-animal strand optimization that FurE and NeuralFur
report. Our contributions are:
\begin{itemize}[leftmargin=*,topsep=1pt,itemsep=1pt,parsep=0pt]
\item A geometry-conditioned patch diffusion prior for animal fur, trained on a synthetic fur dataset that we generate.
\item A reconstruction that pairs this prior with a lightweight multi-view fit: one model, without per-animal training,
reconstructs five species on meshes of any topology in $6.6$--$10.5$\,min each on one GPU.
\item A benchmark of synthetic animals with ground-truth strands, on which the pipeline roughly halves the Chamfer distance
of a single-swatch groom; on the NeuralFur benchmark, our grooms are on par in silhouette IoU and leave less paw skin
uncovered. Code, the trained prior, and the data generator are available at \codeurl; the benchmark will be released.
\end{itemize}

\begin{figure*}[t]
\centering
\includegraphics[width=\textwidth]{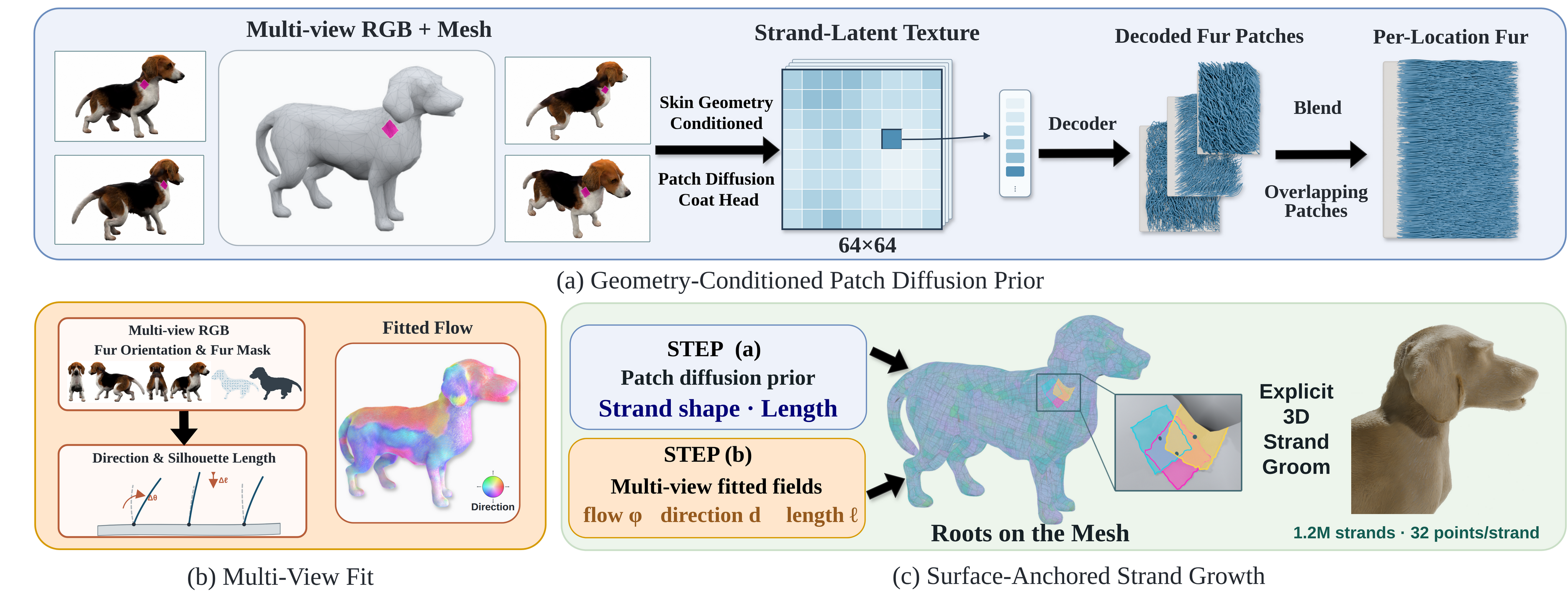}
\caption{Method overview on the beagle. (a) A geometry-conditioned patch diffusion prior samples the fur of every surface
patch, and its coat head predicts the strand length. (b) A multi-view fit estimates the flow, the 3D direction of the visible
fur ($\Delta\theta$), and the length at the silhouette ($\Delta\ell$). (c) Strands grow anchored to the surface.}
\label{fig:overview}
\end{figure*}

\section{Related Work}

\paragraph{Animals and fur.} 3D animal reconstruction fits body models such as SMAL~\cite{smal,barc,genzoo}, learns
template-free shapes from videos~\cite{banmo,magicpony}, or builds volumetric and Gaussian
avatars~\cite{artemis,gart,cho2025dogrecon,borycki2026smalpets,wu2026corgi,frosting}; none of these recovers strands.
NeuralFur~\cite{neuralfur} and the concurrent FurE~\cite{fure} optimize strands for each animal under human-hair priors.
The concurrent AnimalLift~\cite{animallift} learns fur maps on a shared canonical topology and regresses guide strands from
one image.

\paragraph{Learned strand priors.} Neural Strands~\cite{neuralstrands} encodes each strand into a latent code decoded by a
modulated implicit network~\cite{siren,mehta2021modulated}. Learned methods predict grooms from one image~\cite{hairnet,im2haircut,unihair}, from
text~\cite{haar}, or with generative hair models~\cite{groomgen,perm}. DiffLocks~\cite{difflocks}, the closest to our prior, denoises a
scalp texture of strand latent codes with EDM diffusion~\cite{edm,hdit} conditioned on DINOv2 features~\cite{dinov2} of one
image. All these priors live on the human scalp; Sec.~\ref{sec:prior} lists the four changes that carry this design to
patches on animal bodies.

\paragraph{Local priors and strand data.} Local patches let implicit shape models generalize across
objects~\cite{patchnets,lig}, and real-time fur tiles one patch over arbitrary surfaces~\cite{lengyel2001fur}; we instead
learn the fur of a patch as a diffusion prior. Human-hair priors are trained on synthetic or artist-made
hairstyles~\cite{hairnet,difflocks}. For fur, SyntheticFur~\cite{le2021syntheticfur} offers only renderings and the
NeuralFur benchmark no ground-truth strands, so we generate grooms with ground-truth strands for training and
benchmarking.

\paragraph{Orientation and fitting.} Gabor filters and structure tensors measure fur orientation in
images~\cite{gabor_hair,bigun_orientation}, but only as an undirected axis with period $\pi$; NeuralFur resolves the sign with
per-part VLM estimates. Strand reconstruction methods fit each scene by differentiable
rendering~\cite{neuralstrands,neuralhaircut,gaussianhaircut,hairgs,wu2024monohair,takimoto2024drhair,zhou2024groomcap}. Our
fit instead solves a few orientation, direction, and length fields on a fixed mesh in closed form or by fixed-point updates.

\section{Method}\label{sec:method}

\subsection{Overview}\label{sec:overview}
Given calibrated RGB views and a furless body mesh $\mathcal{M}$ with coarse part labels, PatchLocks reconstructs a strand
groom in three steps (Fig.~\ref{fig:overview}): (a) a geometry-conditioned patch diffusion prior samples the fur of every
surface patch, and every root takes its strand shape and length from the samples that cover it
(Sec.~\ref{sec:prior}); (b) a multi-view fit sets the quantities that the images observe
(Sec.~\ref{sec:fit}); (c) strands grow anchored to the surface (Sec.~\ref{sec:stitch}). At run time, the flow of (b) is solved first, because the
patch frames follow it; the prior is then sampled and the strands are grown, and the direction and length of (b) are corrected
last. The supplement tabulates where
each quantity of the groom comes from and why.

\subsection{Step (a): Geometry-Conditioned Patch Diffusion Prior}\label{sec:prior}\label{sec:diffusion}

Our prior keeps the latent strand texture and the EDM training~\cite{edm} of DiffLocks~\cite{difflocks} and changes four
things: surface patches replace the scalp map, several views are fused with visibility instead of one image, skin geometry
conditions the denoiser, and the training data are curved patches cut from full grooms on bodies instead of whole
hairstyles.

A scalp map does not carry over to animals, so we define the prior on small surface patches. A patch is a geodesic
neighborhood of the furless mesh with a local frame, whose tangent axis follows the fur flow (fitted from the images first, Sec.~\ref{sec:fit}), and a $64{\times}64$ UV grid in
which every texel stores a face index and barycentric coordinates; 2D and 3D therefore correspond exactly on a mesh of any
topology. Patches overlap: our animals carry $1{,}143$ to $1{,}850$ of them, $2.8$ to $10.6$\,cm wide, so that a root
typically lies in four to five patches. As in DiffLocks, the fur of a patch is a texture of strand latent codes
$\zcan\in\R^{64}$, decoded by a per-strand codec~\cite{neuralstrands,siren}; we take the codec of DiffLocks and fine-tune
it on procedural fur strands, and train everything else in the prior on our own data. The prior sees a patch only through
its frame, its skin geometry, and its image features, which is what lets one model, trained only on dog bodies, be applied
unchanged to the furless mesh of another species.

How fur lies depends on the skin under it: the same coat hugs a flat back, wraps around a thin leg, and hangs under the
belly. We therefore show the denoiser the shape of the skin under the patch. For a patch with center $\mathbf{o}$, frame
$R=[\mathbf{t}\;\mathbf{b}\;\mathbf{n}]$, and width $w$, the texel at surface point $\mathbf{s}$ with unit normal
$\mathbf{n}_s$ carries seven \emph{skin-geometry channels}
\begin{equation}\label{eq:geo}
\mathbf{g}=\big[\,\mathbf{n}^{\top}(\mathbf{s}-\mathbf{o})/w,\;\;R^{\top}\mathbf{n}_s,\;\;R^{\top}\mathbf{e}_{\uparrow}\,\big]\in\R^{7}:
\end{equation}
the height of the skin above the tangent plane, its normal, and the world up direction $\mathbf{e}_{\uparrow}$, all in the
patch frame, which tell the model how the skin curves and where gravity points. The image evidence comes from a
\emph{condition fuser}: over up to four views that see the patch, it combines DINOv2 features~\cite{dinov2} sampled around
it, the RGB values mapped onto it, and the viewing directions. The denoiser $D$, an EDM U-Net, denoises the latent
texture under both conditions. With $\mathbf{x}_0$ the standardized texture of the codes $\zcan$ of the ground-truth
strands and $\mathbf{y}$ all conditions, it minimizes the masked EDM loss
\begin{equation}\label{eq:prior}
\mathcal{L}=\mathbb{E}\Big[\lambda(\sigma)\,\big\lVert\,\boldsymbol{\omega}^{1/2}\odot m\odot\big(D(\mathbf{x}_0{+}\boldsymbol{\epsilon};\sigma,\mathbf{y})-\mathbf{x}_0\big)\big\rVert^2\,\Big],
\end{equation}
where $\boldsymbol{\epsilon}{\sim}\mathcal{N}(0,\sigma^2 I)$ is the noise, $\lambda$ is the EDM weight, $m$ masks invalid
texels, and $\boldsymbol{\omega}$ up-weights the latent channels that carry clumping. Sec.~\ref{sec:curved} measures what the geometry channels
add.

Absolute length is predicted separately. Before encoding, every training patch is rescaled to a common median arc length,
and its true length is kept only in a vector of per-patch coat parameters (length, lift, curl, and clumping, among others),
which a \emph{coat head} predicts from the fused image features and which also condition the denoiser. The denoiser thus
decides how the strands of a patch rise, bend, curl, and clump on skin of a given shape, and the coat head decides how long
they are (its length correlates with the true one at Pearson $r{=}0.97$ on the validation bodies).

No captured fur strands exist, so we build the training set ourselves. A procedural generator grows full grooms, with
collision against the skin, on random dog bodies drawn from the public SMAL~\cite{smal} shape space of BARC~\cite{barc};
each groom follows one of nine coat types, from ultra-short to long silky and fluffy double coats, or a mixture of two.
We path trace every groom and cut $64$ curved patches from it in exactly the format used at test time, three quarters of them from
thin and curved parts such as legs, paws, tail, ears, and muzzle, each with its ground-truth strands and skin geometry.
The dataset holds $155$ grooms on $100$ bodies and is split by body into $8{,}064$ training, $576$ validation, and
$1{,}280$ test patches (Sec.~\ref{sec:curved}). Starting from a model pretrained on flat procedural patches, training on
them takes under four hours on one RTX~6000 Ada (supplement).

At\label{sec:sample} test time the prior is applied patch by patch. Every patch is sampled once, with $10$ Heun steps,
independently of the others and in batches, so a single pass over the body ($6.7$\,min for
the $1{,}787$ patches of the beagle, image features included) takes the place of the per-animal strand optimization of
earlier methods. Each strand root then takes a blend of the decoded strands that the patches covering it predict at its
location, weighted by the distance to each patch center. The strands are blended in a common frame aligned with the local
flow, so the fur changes smoothly from one patch to the next, and the result is scaled to the coat head's length (details
in the supplement). The prior thus gives every location its own strand shape and length.

\subsection{Step (b): Fitting What Images Observe}\label{sec:fit}\label{sec:decouple}\label{sec:step2}

The prior works in the local frame of each patch and already supplies what images cannot resolve: the strand shape and
the length inside the silhouette. What remains is how the fur is laid out over the body, which the images do show. Step (b)
therefore fits only three fields: at every mesh vertex, the flow $\varphi$ in the tangent plane and the 3D direction
$\mathbf{d}$ of the visible fur, which captures how far it rises off the skin; and per patch, a relative length scale
$\ell$. Each has a closed-form or fixed-point solution, so the reconstruction involves no per-animal gradient descent, and
the whole step takes $30$--$62$\,s (Sec.~\ref{sec:nfcompare}). It uses masks and image orientations rather than RGB, which keeps geometry apart
from unknown color, material, and lighting.

In every view, a structure tensor measures the undirected orientation $\psi^{*}$ of the fur. For the flow, each view that
sees a vertex requires the projected tangent direction to be parallel to $\psi^{*}$; the confidence-weighted constraints
form a $2{\times}2$ tensor in the tangent plane, diffused over the mesh, whose smallest eigenvector is $\varphi$. Its
root-to-tip sign, which an orientation of period $\pi$ cannot give (in a controlled test, a reversed strand stays
reversed; supplement), comes from a smooth anatomical direction field and silhouette votes.

On fluffy coats the visible fur rises off the skin, which a tangent flow cannot express, so we solve the same constraint
without the tangent-plane restriction (drawn as the turn $\Delta\theta$ of a strand in Fig.~\ref{fig:overview}). Each view $v$ that sees a vertex
confines $\mathbf{d}$ to the plane that projects onto the measured image line; with $\mathbf{c}_v$ the unit normal of this
plane and $w_v$ the orientation confidence,
\begin{equation}\label{eq:fit}
A=\textstyle\sum_v w_v\,\mathbf{c}_v\mathbf{c}_v^\top,\qquad \mathbf{d}=\arg\min_{\|\mathbf{d}\|=1}\mathbf{d}^\top A\,\mathbf{d},
\end{equation}
the smallest eigenvector of $A$, diffused over the mesh and signed by the flow. It needs two nonparallel views and is
skipped with a single image.

The length is corrected only where the images show it (the change $\Delta\ell$ in Fig.~\ref{fig:overview}). In every
input view we compare, per patch, the fur thickness outside the furless silhouette in the mask with that of the current
groom, and rescale the strands about their roots by the ratio $\ell$ in a few fixed-point updates, smoothed over
neighboring patches. On thin parts, which the part labels mark and where mesh and images misalign, the correction is
limited: it only shortens the fur on the legs and paws, lengthens it by at most $1.6{\times}$ on the tail and ears, and
skips the face. Elsewhere the length stays that of the prior: in a controlled test (supplement), an
image fit recovers the length at the silhouette but not inside it, where the mask is the same at any length.\label{sec:identify}

\begin{figure*}[t]
\centering
\includegraphics[width=\textwidth]{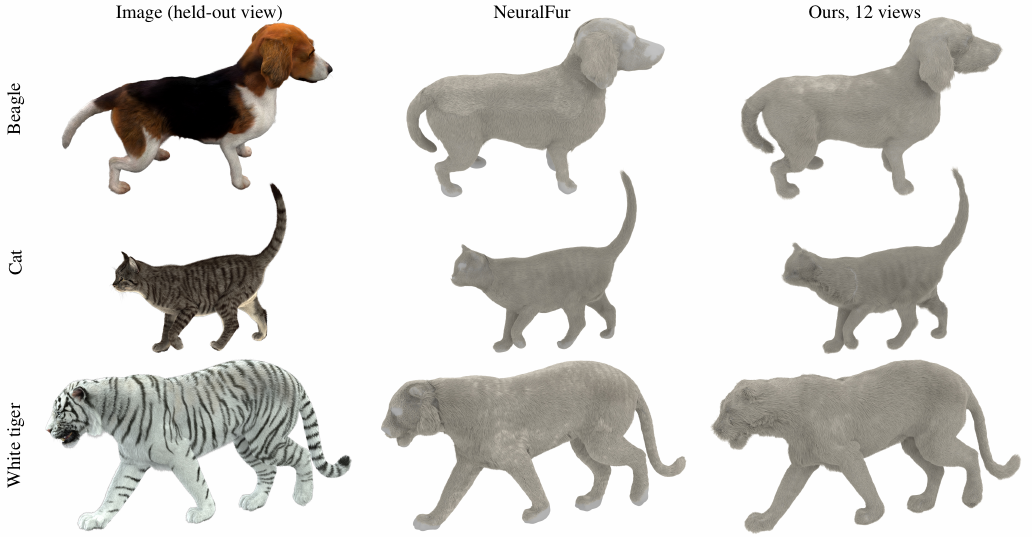}
\caption{Comparison with NeuralFur in views that our 12-view input does not use (NeuralFur was optimized on all 36 views):
the image, NeuralFur's released groom, and ours from 12 views, with 500K strands of the same radius and gray material. The
supplement shows the fox, the panda, and all 24 views.}
\label{fig:nfcompare}
\end{figure*}

\subsection{Step (c): Surface-Anchored Strand Growth}\label{sec:stitch}

We sample $1.2$M roots uniformly by surface area and attach each strand to the mesh by a face index and barycentric
coordinates. At each root, the strand of Step (a) is rotated about the normal so that its root-to-tip chord follows the
fitted flow, bent in its middle and tip toward $\mathbf{d}$ on the body and tail, and scaled by the length correction of
Step (b). The sideways bends of neighboring sampled strands are not coherent and would make them cross, so we scale the
part of each strand that leaves the plane of the normal and the chord to $20\%$; each strand keeps its length and its whole
profile in that plane (the comparisons of Sec.~\ref{sec:synth} are made after this step).
The strand radius is one constant per animal and is not fitted.

\section{Experiments}\label{sec:exp}

We train on the synthetic data of Sec.~\ref{sec:prior} and deploy the same fixed model on the five ARTEMIS~\cite{artemis}
animals released with NeuralFur~\cite{neuralfur}: a beagle, a fox, a cat, a panda, and a white tiger, each with $36$ calibrated
views (path-traced renderings of artist-made animals, not photographs) and NeuralFur's furless mesh. Our fit uses $12$ evenly
spaced views, and we evaluate on the other $24$; NeuralFur fitted its released grooms to all $36$ views, including these, so the
comparison favors NeuralFur. We also run a single input view; the fox, released without part labels, uses our labels (supplement). Gaussian
Haircut~\cite{gaussianhaircut} (GH) and HairGS~\cite{hairgs} are not direct baselines, as their pipelines start from a fitted
FLAME human head; for GH we quote the numbers that NeuralFur reports.
FurE~\cite{fure} and AnimalLift~\cite{animallift} are concurrent; FurE's public code lacks its strand reconstruction, so we compare with it only in reported cost (Sec.~\ref{sec:nfcompare}).

Under each of these $24$ cameras we render the released NeuralFur groom and ours with NeuralFur's strand
count (500K), one common radius (NeuralFur releases none), and one gray material (a standard hair BSDF~\cite{chiang}), so that differences are geometric, and report the silhouette IoU, the precision (rendered fur inside the image silhouette), the recall (image silhouette covered by
rendered fur), and the share of the visible paw skin that the groom leaves uncovered, from the renderer's sub-pixel coverage
of paw skin with and without the groom (supplement); all are means over the $24$ views.
Without ground-truth strands, the 2D orientation error against the images (estimator of Sec.~\ref{sec:step2}) is only a
proxy (supplement). A difference in IoU counts only if it is significant in a
Wilcoxon signed-rank test over the $24$ views ($p<0.05$).

\subsection{Comparison with NeuralFur}\label{sec:nfquant}

\begin{figure*}[t]
\centering
\includegraphics[width=\textwidth]{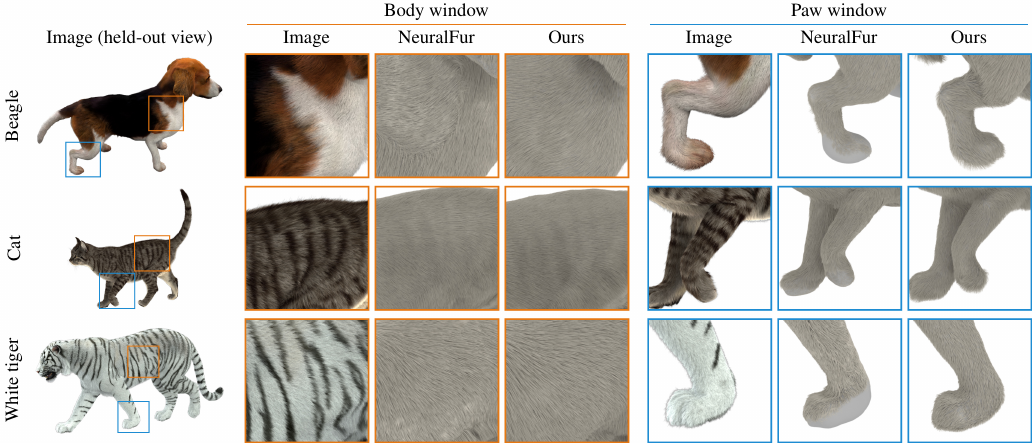}
\caption{Windows of Fig.~\ref{fig:nfcompare} on the body (orange) and on a paw (blue): the image, NeuralFur, and ours.}
\label{fig:nfzoom}
\end{figure*}

\begin{table*}[t]
\centering
\caption{Silhouette IoU, precision (P), recall (R), and uncovered paw skin (Paw) on the 24 views that our 12-view input does
not use. $^{\uparrow}$/$^{\downarrow}$: IoU significantly higher/lower than NeuralFur's. Bold: the better of NeuralFur and ours
from 12 views. $^\dagger$Reported by NeuralFur on an A100; our times are for the beagle on an RTX~4090 ($^e$estimated).}
\label{tab:nf}
\small\setlength{\tabcolsep}{2.4pt}
\resizebox{\textwidth}{!}{%
\begin{tabular}{@{}lr c cccc c cccc c cccc c cccc c cccc@{}}
\toprule
& && \multicolumn{4}{c}{Beagle} && \multicolumn{4}{c}{Cat} && \multicolumn{4}{c}{Fox} && \multicolumn{4}{c}{Panda} && \multicolumn{4}{c}{White tiger} \\
\cmidrule{4-7}\cmidrule{9-12}\cmidrule{14-17}\cmidrule{19-22}\cmidrule{24-27}
Method & Time && IoU$\uparrow$ & P$\uparrow$ & R$\uparrow$ & Paw$\downarrow$ && IoU$\uparrow$ & P$\uparrow$ & R$\uparrow$ & Paw$\downarrow$ && IoU$\uparrow$ & P$\uparrow$ & R$\uparrow$ & Paw$\downarrow$ && IoU$\uparrow$ & P$\uparrow$ & R$\uparrow$ & Paw$\downarrow$ && IoU$\uparrow$ & P$\uparrow$ & R$\uparrow$ & Paw$\downarrow$ \\
\midrule
NeuralFur~\cite{neuralfur} & $\sim$10\,h$^\dagger$ && .785 & \textbf{.879} & .880 & .474 && .759 & \textbf{.893} & .834 & .206 && .894 & \textbf{.962} & .927 & .441 && \textbf{.981} & \textbf{.989} & \textbf{.993} & .160 && .920 & \textbf{.977} & .941 & .336 \\
Ours, 12 views & 9.6\,min && \textbf{.789}\win & .870 & \textbf{.894} & \textbf{.233} && \textbf{.772}\win & .888 & \textbf{.853} & \textbf{.145} && \textbf{.895} & .939 & \textbf{.950} & \textbf{.160} && .968\lose & .980 & .988 & \textbf{.047} && .920 & .964 & \textbf{.952} & \textbf{.135} \\
\quad no 3D direction & 9.5\,min$^e$ && .790\win & .871 & .895 & -- && .775\win & .887 & .858 & -- && .893 & .940 & .947 & -- && .966\lose & .979 & .987 & -- && .920 & .963 & .953 & -- \\
\midrule
Ours, 1 image & 9.2\,min && .789\win & .870 & .894 & -- && .768 & .894 & .843 & -- && .888\lose & .934 & .948 & -- && .956\lose & .971 & .984 & -- && .910\lose & .954 & .952 & -- \\
\bottomrule
\end{tabular}}
\end{table*}

\begin{table*}[t]
\centering
\caption{NeuralFur's consistency metrics on its panda and white tiger (lower is better; $\mu_L\pm\sigma_L$ only describes
the groom). $^\dagger$As reported by NeuralFur~\cite{neuralfur}; below them, its released groom and ours under one protocol. Bold:
lower by more than three seed standard deviations under all three resamplings. Last row: number of the five animals on which
ours is lower / higher by this criterion / neither.}
\label{tab:consist}
\footnotesize\setlength{\tabcolsep}{3.6pt}
\begin{tabular}{@{}l@{\hspace{2pt}}l c c ccc cc c@{}}
\toprule
& & \multicolumn{2}{c}{Fur length} & \multicolumn{3}{c}{Fur curvature} & \multicolumn{2}{c}{Fur orientation} & Silhouette \\
\cmidrule(lr){3-4}\cmidrule(lr){5-7}\cmidrule(lr){8-9}\cmidrule(l){10-10}
& Method & $\mu_L\pm\sigma_L$ (cm) & $\sigma_{\mathrm{loc}}(L)\downarrow$ & $\mathrm{Var}_{\mathrm{glob}}(\kappa)\downarrow$ & $\mathrm{Var}_{\mathrm{loc}}(\kappa)\downarrow$ & $\kappa_{\max}\downarrow$ & $\mathrm{Var}_{\mathrm{loc}}(\mathrm{dir})\downarrow$ & $\mathrm{Var}^{\mathrm{first}}_{\mathrm{loc}}(\mathrm{dir})\downarrow$ & CD$\downarrow$ \\
\midrule
\multicolumn{10}{@{}l}{\emph{Panda}} \\
& GH (2nd stage)$^\dagger$ & $7.322\pm8.06$ & 3.615 & 0.0018 & 0.000789 & 3.10 & 0.317 & 0.302 & 0.001105 \\
& GH (3rd stage)$^\dagger$ & $11.238\pm7.53$ & 4.362 & 0.2318 & 0.352237 & 3.13 & 0.730 & 0.765 & 0.001600 \\
& NeuralFur$^\dagger$ & $5.197\pm1.38$ & 0.283 & 0.0005 & 0.000069 & 1.80 & 0.031 & 0.041 & 0.000261 \\
\cmidrule(l){2-10}
& NeuralFur & $5.190\pm1.38$ & 0.291 & 0.0067 & 0.001721 & 2.93 & \textbf{0.030} & \textbf{0.037} & 0.000258 \\
& Ours, 12 views & $3.345\pm1.11$ & \textbf{0.169} & 0.0028 & 0.002791 & 3.13 & 0.042 & 0.044 & \textbf{0.000183} \\
\midrule
\multicolumn{10}{@{}l}{\emph{White tiger}} \\
& GH (2nd stage)$^\dagger$ & $6.511\pm17.86$ & 8.190 & 0.0144 & 0.006519 & 3.12 & 0.526 & 0.469 & 0.000312 \\
& GH (3rd stage)$^\dagger$ & $9.929\pm17.24$ & 8.087 & 0.4049 & 0.636722 & 3.14 & 0.885 & 0.970 & 0.000553 \\
& NeuralFur$^\dagger$ & $3.555\pm1.46$ & 0.355 & 0.0016 & 0.000210 & 3.05 & 0.030 & 0.035 & 0.000207 \\
\cmidrule(l){2-10}
& NeuralFur & $3.547\pm1.46$ & 0.358 & 0.0089 & 0.001867 & 2.62 & 0.028 & 0.033 & 0.000206 \\
& Ours, 12 views & $2.838\pm1.43$ & \textbf{0.106} & \textbf{0.0020} & 0.001633 & 3.09 & \textbf{0.021} & \textbf{0.022} & \textbf{0.000173} \\
\midrule
\multicolumn{2}{@{}l}{Ours vs.\ NeuralFur, five animals} & -- & 5\,/\,0\,/\,0 & 4\,/\,0\,/\,1 & 0\,/\,0\,/\,5 & 0\,/\,1\,/\,4 & 2\,/\,2\,/\,1 & 3\,/\,1\,/\,1 & 3\,/\,2\,/\,0 \\
\bottomrule
\end{tabular}
\end{table*}

\begin{figure*}[t]
\centering
\includegraphics[width=\textwidth]{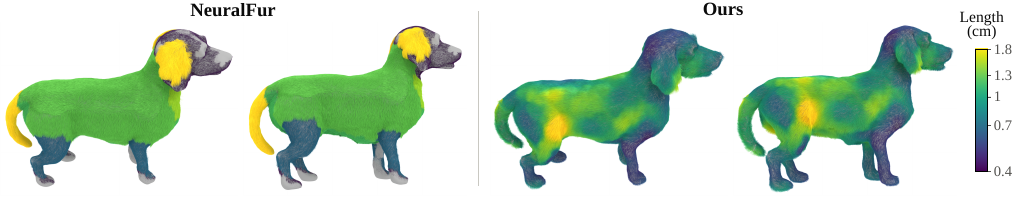}
\caption{Strand length on both sides of the beagle (cm, one log color scale): one length per body part in NeuralFur's
groom, continuous in ours.}
\label{fig:lenmap}
\end{figure*}

\begin{figure}[t]
\centering
\includegraphics[width=\columnwidth]{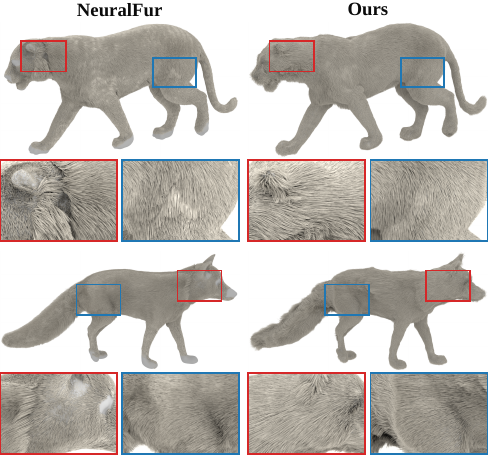}
\caption{Seams of both grooms in the same windows (insets share one contrast stretch). White tiger: length steps at NeuralFur's
part boundaries. Fox: a length step with bare skin at NeuralFur's neck (red), and a crease in our coat at the hip (blue).}
\label{fig:seams}
\end{figure}

Rendered side by side, NeuralFur's grooms and ours are of similar overall quality (Fig.~\ref{fig:nfcompare}); the clearest
difference is on the beagle, where NeuralFur's coat parts along a line from the shoulder over the flank to the hip and ours
stays continuous (Figs.~\ref{fig:nfcompare} and~\ref{fig:nfzoom}). Without per-animal training and in $6.6$--$10.5$\,min per animal, against about $10$\,h reported by NeuralFur
(Sec.~\ref{sec:nfcompare}), our grooms from $12$ views are also on par with NeuralFur in silhouette IoU on these $24$ views
(differences from $-0.013$ to $+0.013$; Table~\ref{tab:nf}). Their precision is lower on all five animals and their recall
higher on all but the panda: our fur covers more of the image silhouettes and also extends slightly beyond them. NeuralFur's
released grooms leave $32\%$ of the visible paw skin uncovered on average, against $14\%$ for ours, which is lower in all $24$ views of every animal (Fig.~\ref{fig:nfzoom}). The difference lies on the feet ($58\%$
vs.\ $15\%$); on the lower legs both leave $14\%$, and on the upper legs NeuralFur leaves less ($5\%$ vs.\ $8\%$). It follows
from roots spread uniformly over the whole mesh and from strands that stay outside the skin (supplement).

NeuralFur assigns one length to each annotated body part, so its lengths are piecewise constant, whereas ours vary continuously (Fig.~\ref{fig:lenmap}). The benchmark has
no true strand lengths, so this shows how the two length fields differ, not which one is closer to the animal. We count two
kinds of seams among the $10$ nearest roots, at equal root density: \emph{length seams}, where the length ratio exceeds $1.5$,
and \emph{direction seams} (partings), where the direction changes by more than $45^\circ$. Length seams hold $1.3$--$2.4\%$
of NeuralFur's roots, at its part boundaries, and at most $0.06\%$ of ours except on the panda ($1.0\%$); this follows from
how the lengths are assigned. Direction seams occur in both grooms, on $1.2$--$2.5\%$ of NeuralFur's roots and
$1.1$--$2.4\%$ of ours: they are fewer in ours on the beagle ($1.1\%$ vs.\ $2.5\%$), about as frequent on the cat and the
white tiger, and more frequent on the fox ($2.4\%$ vs.\ $1.4\%$) and the panda ($2.4\%$ vs.\ $1.3\%$). Fig.~\ref{fig:seams} shows seams of both grooms in the renders: length steps at NeuralFur's part boundaries on the white
tiger and at the fox's neck, where our coat is continuous, and a diagonal crease in our fox's coat at the hip, where
NeuralFur's is smooth. At the white tiger's ear, our fur forms a disordered tuft with more direction seams than NeuralFur's in that window ($180$
vs.\ $122$ roots).

Orientation errors against the images are in the supplement: ours are lower than NeuralFur's on the beagle and the cat and
higher on the other three animals; the 3D
direction of Step (b) lowers our error on all five, at IoU changes of at most $0.003$ (row ``no 3D direction'' of Table~\ref{tab:nf}).  From a single image, the IoU differs from NeuralFur's by $-0.025$ to $+0.009$, and the orientation error is higher
than NeuralFur's on all five animals.

Table~\ref{tab:consist} lists NeuralFur's own ground-truth-free consistency metrics: the values that it reports for itself
and for GH and, below them, its released groom and ours under one protocol (100K random strands, 32 points per strand, mean
of three seeds). Curvature depends on the points per strand (NeuralFur uses 100), so the curvature columns compare only
within each group, and we count a difference only if it holds under three resamplings (supplement). Our grooms then have a lower local variation of strand length on all five animals ($42$--$73\%$ lower; partly by
construction, as NeuralFur's lengths are constant within each body part) and a lower global curvature variance on four; the
other metrics are mixed (last row), with both local direction variances higher on the panda.

\subsection{Whole Animals with Ground-Truth Strands}\label{sec:synth}
The ten held-out SMAL bodies carry full ground-truth grooms (1.0--2.4M strands) and 24 rendered views, 12 of them input.
They come from the generator that produced the training data, which favors our prior, and we did not run NeuralFur on them
(about $10$\,h per animal by its own report), so Table~\ref{tab:synth} compares only our own variants; the comparison with
NeuralFur is on its released grooms (Sec.~\ref{sec:nfquant}). Each reconstructed strand is matched to the ground-truth strand
with the nearest root; we report the relative length error, the error of the lift ratio (normal rise over arc length), a
shape error after normalizing length and azimuth, and the Chamfer distance.

Row A grows one canonical swatch of the pretrained flat-patch model of Sec.~\ref{sec:prior} over the body, with its own roots, lengths, and fit. Rows
B--F share the roots and the image flow: B keeps the root, length, and azimuth of every strand of E but gives it the prior's
median shape over the whole body; E samples the prior at every location, before any image correction; F adds the image fit;
D is E without skin geometry. Sampling at every location (B to E) lowers the lift error from $0.170$ to $0.124$, on nine
bodies, and the shape error from $0.128$ to $0.110$, on all ten; skin geometry (D to E) lowers lift from $0.155$ to $0.124$
and shape from $0.123$ to $0.110$, both on all ten. The full pipeline roughly halves the swatch's Chamfer distance ($3.62$
to $1.76$\,mm); of these $1.86$\,mm, $1.38$ come from A to B, which is not a single factor, $0.22$ from sampling at every
location, and $0.26$ from the image fit. Within the image fit, the length correction at the silhouette lowers the Chamfer
distance on all ten bodies, whereas the bending toward $\mathbf{d}$ lowers the lift error on coats that stand off the skin and raises it slightly on
the flattest ones. The fit configuration was checked against these ten bodies, so we repeat E and F on five bodies generated
after it was frozen: the fit again lowers the Chamfer distance on all five ($2.46$ to $2.07$\,mm) and the lift error on four
(supplement).

\begin{table}[t]
\centering
\caption{Ten held-out synthetic bodies with ground-truth strands (means over bodies; CD in mm). The supplement adds per-body
counts, further variants, and point-based scores.}
\label{tab:synth}
\footnotesize
\setlength{\tabcolsep}{4.5pt}
\begin{tabular}{@{}l@{\hspace{4pt}}lcccc@{}}
\toprule
& Variant & Len.$\downarrow$ & Lift$\downarrow$ & Shape$\downarrow$ & CD$\downarrow$ \\
\midrule
A & One canonical swatch & 0.741 & 0.228 & 0.172 & 3.62 \\
B & Prior, one shape & 0.260 & 0.170 & 0.128 & 2.24 \\
E & Prior per location & 0.260 & 0.124 & 0.110 & 2.02 \\
F & E + image fit (ours) & \textbf{0.231} & \textbf{0.115} & \textbf{0.108} & \textbf{1.76} \\
\midrule
D & E without geometry & 0.256 & 0.155 & 0.123 & 2.06 \\
\bottomrule
\end{tabular}
\end{table}

\subsection{The Prior on Curved Skin}\label{sec:curved}
On the $1{,}280$ curved patches of the ten held-out bodies, we compare the prior with the same
network trained without the skin-geometry input (same fuser and coat head) and
with procedural growth from the same predicted coat parameters (Table~\ref{tab:curved}). Unlike in Table~\ref{tab:synth}, this shape error keeps the azimuth (mean point distance between root-aligned strands,
relative to the ground-truth arc length); the table also lists the errors of the height above the skin and of the root-to-tip
azimuth. The
median shape error over patches (evaluation seed 0) is $0.169$ for the prior, $0.186$ without geometry, and $0.220$ for procedural growth. Paired per patch and
averaged over two evaluation seeds, the mean difference between the prior and
the model without geometry is $-0.018$ (body-clustered $95\%$ CI $[-0.024, -0.012]$), and it excludes zero in every curvature
quintile (supplement). Without geometry, the model loses its advantage over procedural growth on the most curved fifth (mean paired
difference $+0.004$, CI $[-0.008, 0.015]$), whereas the prior still beats procedural growth there in shape but not in azimuth. Per part, the gain over the model without geometry is clearest on the belly ($-26\%$ in the median, on all ten bodies)
and absent on the ears and the front paws (supplement).  The prior has a cost: its raw samples put $3.3\%$ of strand points under the skin (no geometry $4.4\%$, procedural growth
$0.5\%$); they are pushed back when the strands are carried to the roots (supplement), and the final grooms of the five
NeuralFur animals keep $0.1$--$0.9\%$ of their points under the skin.

\begin{table}[t]
\centering
\caption{Curved skin: $1{,}280$ patches of ten held-out bodies (medians over patches; Pen.: mean share of strand points
under the skin). Thin: legs, paws, tail; Head: head, muzzle, ears; Curved: the most curved fifth.}
\label{tab:curved}
\footnotesize
\setlength{\tabcolsep}{2.2pt}
\begin{tabular}{@{}lcccccccc@{}}
\toprule
 & \multicolumn{5}{c}{Shape$\downarrow$} & Height & Azim. & Pen. \\
\cmidrule(lr){2-6}
Method & All & Torso & Thin & Head & Curved & $\downarrow$ & ($^\circ$)$\downarrow$ & (\%)$\downarrow$ \\
\midrule
Procedural & 0.220 & 0.215 & 0.184 & 0.296 & 0.264 & 0.033 & 16.1 & \textbf{0.5} \\
No geometry & 0.186 & 0.161 & 0.162 & 0.274 & 0.278 & 0.032 & 13.1 & 4.4 \\
Ours & \textbf{0.169} & \textbf{0.146} & \textbf{0.151} & \textbf{0.245} & \textbf{0.251} & \textbf{0.028} & \textbf{11.7} & 3.3 \\
\bottomrule
\end{tabular}
\end{table}

\subsection{Cost}\label{sec:nfcompare}
NeuralFur reports about $10$\,h per animal on an A100; FurE~\cite{fure} reports $10$\,h of preprocessing plus $10.5$\,h for NeuralFur, and $1$\,h plus $52$\,min for itself,
on an A5000 with $36$ views.
Given the same furless mesh and $12$ views, the beagle takes $9.6$\,min on an otherwise idle RTX~4090: $24$\,s of preprocessing,
$8.7$\,min in the prior ($6.7$\,min of diffusion sampling, $2.0$\,min to blend the decoded strands at the roots), and $30$\,s for the fit.
Table~\ref{tab:nf} lists the times (the one without the 3D direction is estimated by leaving out its two steps).
Under the same conditions the other four animals take $6.6$--$10.5$\,min; on all five, $86$--$91\%$ of the time is spent in the
prior and $30$--$62$\,s in the fit. The GPUs differ, so these numbers give the order of magnitude rather than an exact ratio.

\section{Conclusion and Limitations}
Our results indicate that a fur prior needs neither a body-wide map nor captured animal fur: learned on local patches of
synthetic grooms and conditioned on the skin it grows from, one model reconstructs five species without per-animal training. The prior supplies the strand shape and the interior length, and a lightweight multi-view fit sets what the images observe, in minutes rather than hours.

The prior learns curved skin from synthetic bodies, and the gap to the benchmark shows on thin parts: leg fur stays nearly straight on the cat ($-1.7^\circ$ from root to tip; NeuralFur $29.2^\circ$; supplement). Neighboring roots share
the same samples, so strands vary less than in real coats, and long coats are predicted too short (by factors of $0.46$--$0.65$
on four synthetic bodies), which the silhouette corrects only at the boundary. The fit has its own failure modes: its fixed cap shortens truly long tails, it can add patch-scale steps in length (fox: $14.1\%$ of the body patches, $6.5\%$
before the fit), and it creases the fox's coat where the image flow is discontinuous (supplement). The root-to-tip sign
comes from an anatomical direction field and coarse part labels and can leave partings. We assume calibrated images and an accurate furless mesh; faces, appearance, deformation, and fur dynamics are outside our scope. All evaluated images are CGI renderings, and photographs of real animals remain untested; the evaluation views lie between our input views, and the estimator that drives
our flow also defines the orientation metric.

\section*{LLM Usage Statement}
We used GPT (OpenAI) to help draw the schematic illustrations. We used Claude (Anthropic), through Claude Code, to assist with
the experiments, including code and analysis, and to help draft and polish the text of the paper.

{
    \small
    \bibliographystyle{ieeenat_fullname}
    \bibliography{PatchLocks}
}

\clearpage
\twocolumn[{\begin{center}{\Large\bf Supplementary Material\par}\vspace{1.2em}\end{center}}]
\renewcommand{\topfraction}{0.95}\renewcommand{\dbltopfraction}{0.95}\renewcommand{\bottomfraction}{0.8}
\renewcommand{\textfraction}{0.05}\renewcommand{\floatpagefraction}{0.8}\renewcommand{\dblfloatpagefraction}{0.8}
\setcounter{topnumber}{4}\setcounter{dbltopnumber}{4}\setcounter{totalnumber}{6}
\setcounter{section}{0}\setcounter{figure}{0}\setcounter{table}{0}
\renewcommand{\theHsection}{S\arabic{section}}\renewcommand{\theHfigure}{S\arabic{figure}}\renewcommand{\theHtable}{S\arabic{table}}
\renewcommand{\thesection}{S\arabic{section}}
\renewcommand{\thetable}{S\arabic{table}}
\renewcommand{\thefigure}{S\arabic{figure}}

This supplement follows the order of the main paper. It gives the implementation details, including the order of the steps and how
the fit configuration was chosen (Sec.~\ref{S:sec:simpl}), and the training-data generator (Sec.~\ref{S:sec:generator}); the
orientation estimator (Sec.~\ref{S:sec:sorient}) and the recoverability test (Sec.~\ref{S:sec:srecover}); the comparison with
NeuralFur in full: all metrics (Sec.~\ref{S:sec:spr}), sampling seeds (Sec.~\ref{S:sec:sseed}), uncovered paw skin
(Sec.~\ref{S:sec:spaw}), and seams and NeuralFur's consistency metrics (Sec.~\ref{S:sec:sconsist}); the synthetic benchmark
(Sec.~\ref{S:sec:ssynth}); the curved-patch test by body part (Sec.~\ref{S:sec:scurved}); and further views of the
NeuralFur animals (Sec.~\ref{S:sec:sfig}). As in the main paper, the $24$ evaluation views of each NeuralFur animal are the views not used by
our $12$-view input; NeuralFur was optimized on all $36$ views.

\section{Implementation details}\label{S:sec:simpl}
The steps run in this order: the flow is solved first, the prior is sampled and carried to the roots, the strands are bent toward
the visible direction, and the silhouette correction runs last, on the assembled groom.

\paragraph{Sources of the groom quantities.} Table~\ref{S:tab:sources} lists where each quantity of the final groom comes from
(the prior, the images, or the growth step) and why.

\begin{table}[t]
\centering
\caption{Sources of the groom quantities. Legs, paws, face, and ears keep the prior's strand shape; only the body and tail
are bent toward the visible direction. The face also keeps the prior's length.}
\label{S:tab:sources}
\footnotesize
\setlength{\tabcolsep}{3pt}
\begin{tabular}{@{}>{\raggedright\arraybackslash}p{2.5cm}>{\raggedright\arraybackslash}p{2.15cm}>{\raggedright\arraybackslash}p{3.15cm}@{}}
\toprule
Quantity & Source & Why \\
\midrule
Strand shape & Prior: samples & far below the pixel scale \\
Interior length & Prior: coat head & not recoverable (Sec.~\ref{S:sec:srecover}) \\
Length on legs, paws, tail, ears & Prior; images only shorten it on legs and paws, lengthen it ${\le}1.6{\times}$ on tail and ears & mesh and images misalign at thin ends \\
Flow axis & Images & hair texture in every view \\
Root-to-tip sign & Anatomical field, silhouette votes & orientation has period $\pi$ \\
Rise of visible fur & Images, ${\ge}2$ views & two views fix its 3D line \\
Length at silhouette & Images & fur visible beyond the mesh \\
Roots, density, radius & Growth & output controls \\
\bottomrule
\end{tabular}
\end{table}

\paragraph{Training.} Body-disjoint splits contain 8,064/576/1,280 training/validation/test patches from 81/9/10 bodies.
Before encoding, every training patch is rescaled to a median arc length of $0.24$ patch widths, and its true length is kept
only in the coat parameters; the coat head's length correlates with the true length at $r{=}0.97$ on the validation bodies
($0.83$ within one coat type). All parts are initialized from an earlier model trained on $8{,}640$ flat procedural patches,
with the geometry inputs zero-initialized; the fine-tuning sees curved patches only and takes $22$\,min for the fuser and
heads and $3.3$\,h for the denoiser on one RTX~6000 Ada.
We use AdamW (batch size 16, weight decay $10^{-4}$) with cosine decay. The fuser and parameter heads train for 3,000 iterations
at initial learning rates $10^{-4}$ and $3{\times}10^{-4}$, using field regression and Gaussian negative log-likelihood.
Freezing them, we train the denoiser for 20,000 iterations at $2{\times}10^{-4}$ with masked, channel-weighted EDM denoising loss,
10\% condition dropout, and EMA 0.999. Evaluation on 400 validation patches (40 sampling steps) selects the 16,000-iteration checkpoint.
The denoiser is a U-Net of width 256 with an attention bottleneck (19.9M parameters) on the $64{\times}64$ grid of 64-D codes; training noise
levels follow $\ln\sigma\sim\mathcal{N}(-0.4,1.2^2)$, and each training patch is seen in 1, 2, 3, or 4 views with probabilities
0.2/0.2/0.2/0.4.
\paragraph{Sampling.} EDM's Heun sampler on the Karras schedule ($\rho{=}7$, $\sigma$ from 80 to 0.002) with 10 steps and
classifier-free guidance 1.5, both at deployment and in the curved-patch test (main paper, Table~4). Each patch uses up to four views; DINOv2 ViT-L/14 features (with registers) are
computed at 896 pixels on a crop of the patch's bounding box enlarged by $1.2$. One sample is drawn per patch.
\paragraph{3D direction.} With $J_v$ the Jacobian of the projection in view $v$ at a vertex and
$\mathbf{m}_v=(-\sin\psi^{*}_v,\cos\psi^{*}_v)^\top$ the image normal of the measured line, the projection $J_v\mathbf{d}$ of a
3D direction is parallel to the line if $\mathbf{m}_v^\top J_v\mathbf{d}=0$, that is, if
$\mathbf{d}\perp\mathbf{c}_v=J_v^\top\mathbf{m}_v/\|J_v^\top\mathbf{m}_v\|$, the unit normal of the plane that projects onto
the line; this is the $\mathbf{c}_v$ of Eq.~3 of the main paper. A vertex is used in a view if it faces the camera ($\mathbf{n}\cdot(\mathbf{c}-\mathbf{x})>0.25\,\|\mathbf{c}-\mathbf{x}\|$),
passes a z-buffer test at a quarter of the image resolution with $1\%$ depth tolerance, and projects inside the mask. The
Jacobian is obtained by finite differences ($10^{-4}$ of the bounding-box diagonal). The tensor field is smoothed by 20 steps of
$A\leftarrow\frac12A+\frac12\bar A_{\mathcal{N}}$ over the one-ring.
\paragraph{Flow.} The image orientation is measured with a structure tensor that down-weights step edges such as stripes
and silhouettes (Sec.~\ref{S:sec:sorient}). The undirected flow is the smallest eigenvector of the $2{\times}2$ tensor of the
confidence-weighted view constraints in the tangent plane, diffused over the mesh; its root-to-tip sign comes from a smooth
anatomical direction field and silhouette votes, combined in one sparse linear system over the mesh.
\paragraph{Strand transfer.} For a root, the patches that cover it are weighted by a Gaussian of the distance to the patch
center; the decoded strands of the four nearest texels of each patch are rotated about the root normal into a frame aligned
with the local flow and averaged. Roots with no texel sample of any patch within $1.5$ texel spacings ($8$--$29\%$ of the
roots on the five animals, $19\%$ on the beagle) take the shape of the patch with the nearest texel instead of a blend. Roots
whose decoded strands loop (mean straightness below $0.5$; at most $0.6\%$ of the roots) keep a straight strand along the
normal, and strand points that fall under the skin are pushed back above it. Each strand is then scaled about its root to the
coat head's length, interpolated in log space between the four nearest patch centers.
\paragraph{Bending.} Each strand keeps its root section and bends its middle and tip toward $\mathbf{d}$, weighted by the
eigenvalue gap of $A$: $u_0{=}0.2$, $u_1{=}0.6$, confidence threshold $0.3$, body and tail only.
\paragraph{Prior length.} Before the interpolation to the roots (main paper, Sec.~3.2), the coat head's per-patch log length is
smoothed over the eight nearest patch centers of the same body part with Gaussian weights whose width is the median distance
between nearest patch centers, in two passes.
\paragraph{Silhouette correction.} 90th percentile of the thickness outside the furless silhouette per patch, shrinkage
$n/(n+100)$ with $n$ samples, per-iteration ratio clipped to $[0.6,1.7]$, two smoothing passes over eight neighboring patches,
four iterations, best input-view IoU kept; legs and paws may only shrink, face patches are skipped. After each iteration, the
cumulative per-patch scale is smoothed in two more passes over neighboring patches and capped at $1.6$ on the tail, the tail base,
and the ears. The cap holds per patch; since strand lengths are interpolated between patches, $5.5\%$ of the white tiger's ear
strands exceed it (at most by a factor of $2.25$). In the part annotation of the white tiger, one front leg, from the elbow to the
toes ($63$ patches), is labeled as face; for this step only, we relabel it as legs and paws, so that its fur may only shrink
instead of being skipped. The part fields used for the flow and the bending keep the original labels.
\paragraph{Choice of the fit configuration.} The prior-length smoothing, the cap, and the smoothing of the cumulative scale were
chosen on the $12$ input views of the five NeuralFur animals only, with the ten synthetic bodies as a check that the fit does no
harm; no evaluation view was rendered or scored during the selection. The criteria were registered before any result: on the
synthetic bodies, a Chamfer distance after the fit no larger than before it on at least nine bodies, and mean Chamfer distance,
lift, and shape errors within $2\%$ of the previous configuration; on the real animals, a 90th percentile of the per-patch scale of
tail, tail base, and ears of at most $1.6$, and a share of body patches whose strand length differs from a neighboring patch by more
than a factor of $1.5$ of at most $10\%$, or of the value before the fit plus two points if that is larger. No candidate
configuration met all criteria;
the chosen one is a compromise built on the closest candidate. It does no harm on the synthetic bodies (Chamfer distance not larger
than before the fit on all ten, mean $+1.3\%$ over the previous configuration) and keeps the tail and ear scales within $1.6$, but
measured against its own groom before the fit, the share of such steps on the fox grows from $6.5\%$ to $14.1\%$, above the
$10\%$ limit. The cap is a
fixed constant and shortens truly long tails: on the synthetic bodies, the mean log ratio of predicted to true tail length falls
from $-0.114$ to $-0.177$, and the tail fur of body 090 keeps $72\%$ of its true length.
Sec.~\ref{S:sec:ssynth} repeats the comparison before and after the fit on five bodies generated after this choice.
\paragraph{Inference precision.} DINOv2 features are computed in half precision; on the beagle this changes sampled latents by
$0.08\%$ relative, compared with $53\%$ between sampling seeds.
\paragraph{Flow alignment.} Rotation about the root normal to the fitted flow; lateral deviation scaled by $0.2$.
\paragraph{Fox part labels.} NeuralFur releases the fox without part labels. We label its patches with the geometric labeling
of our training generator (head, ears, body, tail base, tail, legs, paws from patch positions relative to the body axis), which
swapped the head and tail ends; we fixed the ends by hand, relabeled tail-tip patches that hang to paw height as tail, kept only
the top of the head as ears, and assigned the neck to the body. The labels select where strands are bent, where silhouettes may
only shorten fur, and the body and limb regions of the metrics.

\paragraph{Rendering for evaluation.} Cycles with a fiber shader, 64 samples, $1920{\times}1080$, camera-attached lights, one
uniform color. NeuralFur's grooms are released without a strand radius; we give their 500K strands the radius at which they cover as
much as our 1.2M strands, $\sqrt{1.2\text{M}/500\text{K}}\approx1.55$ times ours, and render our grooms subsampled to 500K strands at
that same radius (our radius scaled by $1.50$--$1.55$).

\section{Training data generator}\label{S:sec:generator}
\paragraph{Bodies and grooms.} Body shapes are drawn at random from the public SMAL~\cite{smal} dog shape space of
BARC~\cite{barc} ($30$ shape coefficients from $\mathcal{N}(0,0.5^2)$ and seven limb log-scales, in a standing pose, with body
lengths of $0.40$--$0.75$\,m), subdivided, and labeled with 17 parts; bald regions cover the eyes and the nose tip. We use 135 grooms on 90 bodies (one or two per body;
bodies whose index is $7 \bmod 10$ are used for validation) and hold out bodies 90--99 entirely, with two grooms each.
Colors follow one of six schemes. Each groom has
1.0--2.4M roots allocated by surface area, follows a smooth anatomical flow field, and is grown with collision
against the skin. A coat is either one of the nine types in Table~\ref{S:tab:coats} or, with probability $0.5$ per groom, a
mixture of two types with a random weight (scale-like parameters interpolated in log space), so that individual
attributes are not tied to a type. Per-part multipliers lengthen or lift fur on the neck, chest, and tail and keep
it shorter and flatter on legs, paws, and muzzle.

\paragraph{Rendering and patches.} Each groom is path traced with a fiber shader from 24 cameras on a jittered
ring around the body (elevation $0$--$35^\circ$) and 34 close-up cameras on the head, paws, and tail, with
randomized lighting rig, exposure, and background. Overlapping geodesic patches have a radius of $3.5\%$ of the
body's bounding-box diagonal (patch widths of $3.7$--$6.7$\,cm on the test bodies) and contain several thousand strands. From each groom
we cut 64 patches in exactly the deployment format (view selection, crops, visibility); 48 of them come from
legs, paws, tail, tail base, ears, muzzle, and head. Every patch stores its ground-truth strands in the patch frame,
the latent targets, the coat parameters, and the local geometry used for conditioning.

\begin{table}[h]
\centering
\caption{Sampling ranges of the nine coat types (uniform within each range). Length in mm on bodies of dog
scale; elevation of the root segment in degrees; curl amplitude in m; curl frequency in turns per strand;
clump, gravity, and noise are dimensionless weights.}
\label{S:tab:coats}
\scriptsize
\setlength{\tabcolsep}{2pt}
\begin{tabular}{@{}lccccccc@{}}
\toprule
Coat & Length & Elev. & Curl amp. & Curl freq. & Clump & Gravity & Noise \\
\midrule
Ultra short & 4--8 & 5--15 & 0--.004 & .3--.6 & 0--.05 & .02--.05 & .01--.03 \\
Short dense & 8--14 & 8--22 & 0--.010 & .4--.9 & 0--.12 & .02--.07 & .01--.04 \\
Short double & 12--22 & 15--35 & 0--.008 & .3--.7 & 0--.10 & .03--.10 & .02--.05 \\
Wiry & 15--30 & 20--45 & .010--.028 & 1.5--2.6 & .05--.20 & .06--.18 & .05--.10 \\
Wavy & 30--60 & 10--30 & .012--.030 & .6--1.1 & .10--.30 & .10--.30 & .03--.07 \\
Curly & 25--50 & 20--50 & .030--.070 & 1.2--2.2 & .20--.50 & .03--.10 & .04--.08 \\
Long golden & 40--80 & 10--25 & .008--.022 & .4--.9 & .10--.35 & .28--.52 & .03--.06 \\
Long silky & 50--100 & 5--15 & 0--.012 & .4--.8 & .10--.35 & .45--.72 & .02--.05 \\
Fluffy double & 30--60 & 35--65 & .005--.020 & .5--1.0 & .10--.30 & .08--.22 & .04--.08 \\
\bottomrule
\end{tabular}
\end{table}

\section{Orientation measurement}\label{S:sec:sorient}
\paragraph{Estimator.} The orientation field of an image (input views and evaluation alike) is computed on the log luminance
$\log(Y+0.03)$. A difference of Gaussians ($\sigma{=}0.7$ and $2.0$\,px) keeps the texture at the scale of single hairs. The
edge measure $e=\|\overline{\nabla L}\|^2/\overline{\|\nabla L\|^2}$, where $L=G_{0.8}*\log(Y+0.03)$ and bars denote Gaussian smoothing
with $\sigma{=}3$\,px, is close to one at step edges---stripes, color patches, silhouettes---and close to zero across
fine hairs, whose gradients alternate in sign. A structure tensor of the band-passed image is accumulated by normalized
convolution with weights $(1-e)^2$ (integration scale $4$\,px); its dominant eigenvector, rotated by $90^\circ$, is the hair
direction, and coherence times effective weight is the confidence. The same function is applied to the image and to the
uniform-color rendering of a groom. Orientation error is the confidence-product-weighted mean of the acute angular difference
on the mask intersection eroded by a $9{\times}9$ window, averaged over views.

\paragraph{Second reference.} Table~\ref{S:tab:sold} repeats the 12-view comparison with the plain luminance structure tensor
($\sigma{=}4$), an estimator that our flow does not use. On the cat and the white tiger it follows the stripes, which run
across the fur, so the absolute errors are much higher for every method.

\begin{table}[h]
\centering
\caption{Orientation error (degrees, 24 evaluation views) with the plain luminance structure tensor as the reference.}
\label{S:tab:sold}
\small
\begin{tabular}{@{}lccccc@{}}
\toprule
Method & Beagle & Cat & Fox & Panda & Tiger \\
\midrule
NeuralFur & 33.2 & \textbf{34.8} & \textbf{27.2} & \textbf{20.8} & \textbf{31.4} \\
Ours, 12 views & \textbf{30.4} & 35.5 & 27.5 & 22.0 & 34.3 \\
\quad no 3D direction & 31.0 & 35.7 & 27.8 & 24.4 & 36.4 \\
\bottomrule
\end{tabular}
\end{table}

\begin{figure*}[t]
\centering
\includegraphics[width=\textwidth]{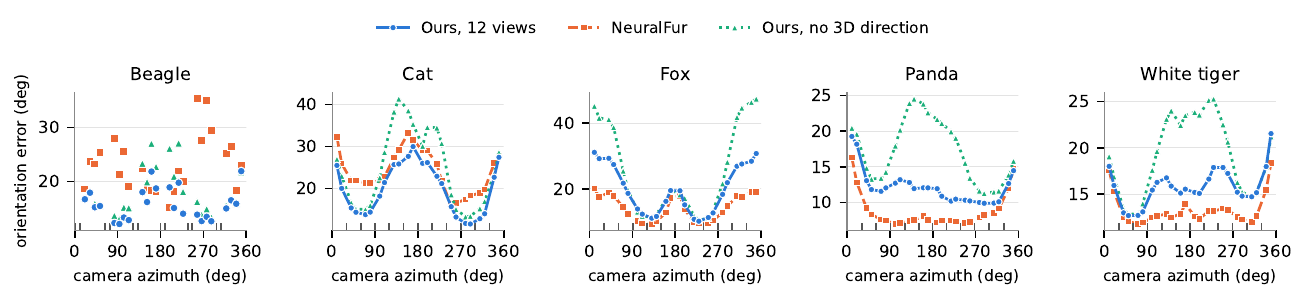}
\caption{Orientation error of each of the 24 evaluation views against the camera azimuth (relative to view 0; short ticks: the 12
input views). Vertical scales differ across animals; compare methods within each panel. The beagle's cameras lie on two interleaved rings and are shown as points only.}
\label{S:fig:sperview}
\end{figure*}

\paragraph{Per view.} Fig.~\ref{S:fig:sperview} plots the orientation error of every evaluation view against the camera azimuth.
NeuralFur's advantage on the fox, the panda, and the white tiger is spread over most views; the 3D direction mostly lowers our
error where the cameras look along the body axis (around $180^\circ$ for the cat, the panda, and the white tiger, around $0^\circ$ for
the fox), where the tangent flow is foreshortened. Averaged over the eight evaluation views closest to the rear (azimuth within
about $50^\circ$ of $180^\circ$), the body error drops from $38.4^\circ$ to $23.9^\circ$ on the cat (NeuralFur $28.9^\circ$), from
$22.7^\circ$ to $10.6^\circ$ on the panda ($7.0^\circ$), and from $25.5^\circ$ to $15.3^\circ$ on the white tiger ($12.7^\circ$).

\section{Recoverability test}\label{S:sec:srecover}
Sec.~3.3 of the main paper summarizes a controlled test of what an image fit can recover. Temporary short segments rooted on the
surface are splatted as isotropic screen-space Gaussians into a soft opacity, which is compared with the fur mask (binary cross
entropy and soft IoU), and their projected direction is compared with the image orientation through a term of period $\pi$. We
optimize one variable at a time from a wrong initialization, at a silhouette boundary and in an interior where the mask is
saturated. For orientation, Table~\ref{S:tab:identifiability} gives the wrong-sign rate and residual angle after a $180^\circ$-flipped
initialization; for length, the angle is fixed to ground truth and entries are median relative errors. The primary direction
setting includes the orientation term; its control uses the silhouette only.

\begin{table}[h]
\centering
\caption{Controlled identifiability of an image fit. The $\pi$-periodic orientation term cannot recover the directed sign; length
is recovered at a visible boundary but not in a saturated interior.}
\label{S:tab:identifiability}
\setlength{\tabcolsep}{4pt}
\small
\begin{tabular}{lcc}
\toprule
Regime & Primary setting & Control \\
\midrule
\multicolumn{3}{l}{\emph{Direction: wrong-sign rate / residual}} \\
Boundary & $1.00/179.4^\circ$ & $1.00/179.2^\circ$ \\
Interior & $1.00/171.9^\circ$ & $1.00/164.6^\circ$ \\
\multicolumn{3}{l}{\emph{Length: median relative error, angle fixed}} \\
Boundary & $0.0\%$ & -- \\
Interior & $339\%$ & -- \\
\bottomrule
\end{tabular}
\end{table}

\section{Full benchmark}\label{S:sec:spr}
Table~\ref{S:tab:sbench} completes Table~1 of the main paper with the 2D orientation error over the whole animal, the body, and the
limbs. Without ground-truth strands, this error only measures how well the projected strands follow the hair texture of the
images, with the estimator of Sec.~\ref{S:sec:sorient} that also drives our flow; it is a proxy. NeuralFur fits orientation maps of
all $36$ views, including the evaluated ones, while our grooms see $12$. Our error is significantly lower on the beagle and the
cat ($15.9^\circ$ and $19.9^\circ$ vs.\ $23.2^\circ$ and $24.0^\circ$, lower in $21$ and $24$ of the $24$ views) and higher on the fox,
the panda, and the white tiger, by $5.5^\circ$, $3.4^\circ$, and $2.5^\circ$. Without the 3D direction, our error is higher on all five
animals, by $2.3$--$5.6^\circ$, at IoU changes of at most $0.003$; from a single image, it is higher than NeuralFur's on every animal.

\begin{table*}[t]
\centering
\caption{Full benchmark on the 24 views of the five NeuralFur animals that are not used by our 12-view input (mean over views):
silhouette IoU and 2D orientation error in degrees over the whole animal, the body, and the limbs. NeuralFur was optimized on all
36 views, including these. $^{\uparrow}$/$^{\downarrow}$: significantly better/worse than NeuralFur (Wilcoxon signed-rank test over the
24 views, $p<0.05$). Bold: the better of NeuralFur and ours from 12 views at the shown precision. The orientation error is a
proxy without ground-truth strands.}
\label{S:tab:sbench}
\small\setlength{\tabcolsep}{2.4pt}
\resizebox{\textwidth}{!}{%
\begin{tabular}{@{}l c cccc c cccc c cccc c cccc c cccc@{}}
\toprule
&& \multicolumn{4}{c}{Beagle} && \multicolumn{4}{c}{Cat} && \multicolumn{4}{c}{Fox} && \multicolumn{4}{c}{Panda} && \multicolumn{4}{c}{White tiger} \\
\cmidrule{3-6}\cmidrule{8-11}\cmidrule{13-16}\cmidrule{18-21}\cmidrule{23-26}
Method && IoU & Ori. & Body & Limbs && IoU & Ori. & Body & Limbs && IoU & Ori. & Body & Limbs && IoU & Ori. & Body & Limbs && IoU & Ori. & Body & Limbs \\
\midrule
NeuralFur~\cite{neuralfur} && .785 & 23.2 & 25.3 & 22.5 && .759 & 24.0 & 22.1 & 20.8 && .894 & \textbf{14.3} & \textbf{14.1} & \textbf{12.7} && \textbf{.981} & \textbf{8.8} & \textbf{7.7} & \textbf{9.4} && .920 & \textbf{13.3} & \textbf{12.2} & \textbf{14.6} \\
Ours, 12 views && \textbf{.789}\win & \textbf{15.9}\win & \textbf{14.9}\win & \textbf{20.9} && \textbf{.772}\win & \textbf{19.9}\win & \textbf{17.2}\win & \textbf{18.5}\win && \textbf{.895} & 19.8\lose & 19.0\lose & 14.2\lose && .968\lose & 12.2\lose & 10.0\lose & 12.9\lose && .920 & 15.8\lose & 14.0\lose & 15.9\lose \\
\quad no 3D direction && .790\win & 18.2\win & 18.1\win & 21.1 && .775\win & 24.7 & 24.8 & 19.5\win && .893 & 25.4\lose & 25.8\lose & 15.6\lose && .966\lose & 17.3\lose & 17.4\lose & 13.1\lose && .920 & 19.2\lose & 18.5\lose & 16.0\lose \\
\midrule
Ours, 1 image && .789\win & 31.3\lose & 32.4 & 32.1\lose && .768 & 33.8\lose & 34.5\lose & 29.1\lose && .888\lose & 34.3\lose & 34.3\lose & 27.3\lose && .956\lose & 31.8\lose & 29.2\lose & 28.4\lose && .910\lose & 27.5\lose & 26.0\lose & 25.8\lose \\
\bottomrule
\end{tabular}}
\end{table*}

\section{Sampling seeds}\label{S:sec:sseed}
Table~\ref{S:tab:sseed} repeats the 12-view setting with different random seeds for the roots, the diffusion noise, and the
strand transfer. The standard deviation over seeds is at most $0.2^\circ$ for the orientation errors and $0.001$ for the IoU, far below
the differences to NeuralFur. Every significant difference to NeuralFur in IoU (Table~1 of the main paper) and in orientation
(Table~\ref{S:tab:sbench}) holds for each seed, and each seed leaves less of the visible paw skin uncovered than NeuralFur in all
$120$ views (Sec.~\ref{S:sec:spaw}).

\begin{table}[h]
\centering
\caption{12-view results over sampling seeds on the 24 evaluation views (mean $\pm$ standard deviation; number of seeds in
parentheses); Ori., Body, Limbs: 2D orientation error in degrees.}
\label{S:tab:sseed}
\small
\setlength{\tabcolsep}{3pt}
\begin{tabular}{@{}lcccc@{}}
\toprule
Animal & IoU & Ori. & Body & Limbs \\
\midrule
Beagle (3) & 0.789$\pm$0.000 & 15.9$\pm$0.0 & 14.9$\pm$0.0 & 21.1$\pm$0.2 \\
Cat (3) & 0.772$\pm$0.000 & 20.0$\pm$0.1 & 17.4$\pm$0.2 & 18.5$\pm$0.2 \\
Fox (3) & 0.895$\pm$0.001 & 19.8$\pm$0.1 & 18.8$\pm$0.2 & 14.2$\pm$0.2 \\
Panda (3) & 0.968$\pm$0.000 & 12.1$\pm$0.0 & 10.0$\pm$0.1 & 12.8$\pm$0.1 \\
White tiger (3) & 0.920$\pm$0.000 & 15.8$\pm$0.1 & 13.8$\pm$0.1 & 15.9$\pm$0.1 \\
\bottomrule
\end{tabular}
\end{table}

\section{Uncovered paw skin}\label{S:sec:spaw}
\paragraph{Measurement.} The paw renders repeat the benchmark renders of each groom and evaluation view (cameras, strands, radius,
mesh), but mark the paw skin of the furless mesh. An arbitrary output variable of the path tracer records, per pixel, the
fraction of camera samples whose first hit is paw skin; it does not depend on color or lighting. With $S_{\mathrm{fur}}$ and
$S_{\mathrm{mesh}}$ the sums of this coverage over the image with and without the groom, $S_{\mathrm{fur}}/S_{\mathrm{mesh}}$ is the share
of the visible paw skin left uncovered; it includes skin seen between strands at sub-pixel scale. The paws are the part label of
our pipeline (feet and lower legs), with labeling errors corrected for this measurement (\eg, a white-tiger front leg labeled as
face); the feet are the lowest third of each paw, and the upper legs are the label above the paws. We report the mean over the $24$
views, rendered with $16$ samples per pixel.

\paragraph{Results.} Over the five animals, NeuralFur's released grooms leave $32\%$ of the visible paw skin uncovered and ours
$14\%$ (Table~1 of the main paper); ours is lower in all $24$ views of every animal, and each of three sampling seeds gives $14\%$
and is lower in all $120$ views. The gap lies on the feet ($58\%$ vs.\ $15\%$). On the lower legs, both leave $14\%$ (ours lower in
$49$ of $120$ views), and on the upper legs NeuralFur leaves less skin visible than ours ($5\%$ vs.\ $8\%$; ours lower in $17$ of $120$).

\begin{figure*}[p]
\centering
\includegraphics[height=0.78\textheight]{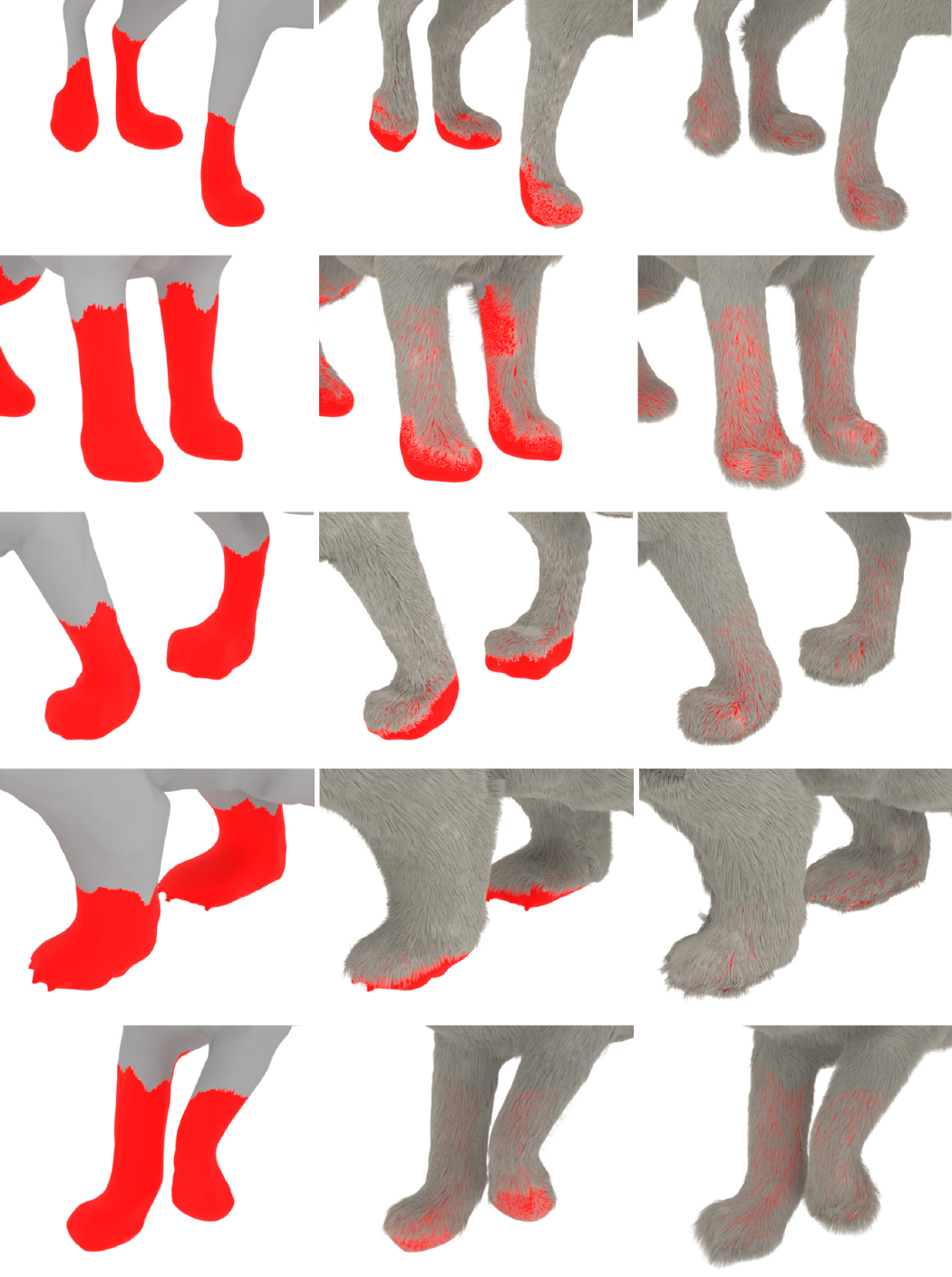}
\caption{Paw skin left uncovered by the fur, in views not used by our 12-view input (NeuralFur was optimized on all views). Rows:
fox, beagle, white tiger, panda, and cat; for each animal, the view with the largest visible paw area among its 24 views not used by
our input (fox 0014, beagle 0016, white tiger 0005, panda 0005, cat 0005). Left: the furless mesh with the paw region (foot and lower
leg) shaded red, \ie, the paw skin visible from this camera. Middle: NeuralFur's released groom. Right: ours (12 input views, seed
0). Both grooms use the same strands, strand radius, cameras, lights, and mesh as in Table~1 of the main paper (500K strands with
the same median strand radius, uniform gray fur); only the paw skin is recolored, so red in the middle and right columns is paw skin
that the fur leaves uncovered. Fraction of the visible paw skin left uncovered in these views (NeuralFur vs.\ ours): fox $41\%$
vs.\ $18\%$, beagle $46\%$ vs.\ $28\%$, white tiger $28\%$ vs.\ $13\%$, panda $16\%$ vs.\ $6\%$, cat $21\%$ vs.\ $16\%$. Averaged over
these 24 views of each of the five animals, it is $32\%$ vs.\ $14\%$ (feet only: $58\%$ vs.\ $15\%$), lower for ours in all 120
views. NeuralFur's uncovered areas are mostly on the soles and toes.}
\label{S:fig:spaw}
\end{figure*}

\paragraph{Causes.} The gap follows from where the roots are and whether the strands stay outside the skin; the prior plays no
part in it. Our $1.2$M roots are spread uniformly by area over the whole mesh, feet included, and our strand points are pushed
out of the skin. NeuralFur's released roots lie on the mesh, but on the beagle, the fox, the panda, and the white tiger it places
almost no roots on the soles (root density $1$--$7\%$ of its average) and none on $16$--$44\%$ of the upper foot surface (no root
within five mean root spacings), and $28$--$64\%$ of the points of its foot strands lie inside the furless mesh, against at most
$2.5\%$ for ours. Since real paw pads are bare, we repeat the measurement without the downward-facing soles: the share is then
$31\%$ for NeuralFur and $15\%$ for ours, lower for ours in $119$ of $120$ views. Fig.~\ref{S:fig:spaw} shows one view per animal.

\paragraph{Leg fur.} Measured from root to tip, the leg strands of our grooms bend by $19.5^\circ$ and $14.9^\circ$ on two of three
profiled synthetic bodies (ground truth $21.7^\circ$ and $15.5^\circ$), but by $-1.7^\circ$ on the cat, where NeuralFur's bend by
$29.2^\circ$.

\section{NeuralFur's consistency metrics}\label{S:sec:sconsist}
NeuralFur evaluates its grooms with metrics that need no ground truth: the local variation of strand length among neighboring
roots ($\sigma_{\mathrm{loc}}(L)$), the global and local variances of the turning angle along the strands
($\mathrm{Var}_{\mathrm{glob}}(\kappa)$, $\mathrm{Var}_{\mathrm{loc}}(\kappa)$), the largest turning angle ($\kappa_{\max}$), the
local variances of the strand direction and of the direction of the first segment ($\mathrm{Var}_{\mathrm{loc}}(\mathrm{dir})$,
$\mathrm{Var}^{\mathrm{first}}_{\mathrm{loc}}(\mathrm{dir})$), and the Chamfer distance (CD) between the strand tips and the NeuS
surface of the animal; lower is better for all seven. Our implementation reproduces all $27$ values that NeuralFur reports for
its own grooms of the panda, the white tiger, and the cat. Table~\ref{S:tab:sconsist} compares the released NeuralFur grooms
with ours from 12 views, without the 3D direction, and from a single image. All are subsampled to 100K random strands (seeds 0, 1, 2) and resampled to 32 points by arc length;
neighbors are the 10 nearest roots; lengths are in cm through NeuralFur's metric scale of each animal, and CD is in squared
scene units, so it compares methods only within an animal. Turning-angle metrics depend on the number and spacing of the
points, so we repeat every comparison with two other resamplings applied to both grooms (linear interpolation by point index to
32 points, as in NeuralFur's export, and 16 points by arc length) and mark the entries whose conclusion changes.

Two asymmetries must be kept in mind. NeuralFur's lengths are constant within each body part, so its $\sigma_{\mathrm{loc}}(L)$
arises only at part boundaries, whereas our lengths are smoothed across neighboring patches of each part
(Sec.~\ref{S:sec:simpl}); part of our advantage there is thus by construction. CD is measured against the
NeuS surface toward which NeuralFur's training loss pulls its strands, whereas our pipeline never uses this surface.

Under all three resamplings, our grooms from 12 views have a lower $\sigma_{\mathrm{loc}}(L)$ on all five animals (by
$42$--$73\%$), a lower $\mathrm{Var}_{\mathrm{glob}}(\kappa)$ on four (by $57$--$91\%$), and a lower
$\mathrm{Var}^{\mathrm{first}}_{\mathrm{loc}}(\mathrm{dir})$ on three; their CD is lower on three animals (beagle and white tiger
$-16\%$, panda $-29\%$) and higher on two (fox $+12\%$, cat $+112\%$). Their $\mathrm{Var}_{\mathrm{loc}}(\mathrm{dir})$ is higher on
the fox and the panda, and their $\mathrm{Var}^{\mathrm{first}}_{\mathrm{loc}}(\mathrm{dir})$ on the panda;
$\mathrm{Var}_{\mathrm{loc}}(\kappa)$ changes its conclusion with the resampling on all five animals. Each of our grooms contains a
few nearly folded strands ($\kappa_{\max}$ of $3.06$--$3.13$\,rad from 12 views), so our $\kappa_{\max}$ is never lower than
NeuralFur's. Without the 3D direction and from a single image, $\sigma_{\mathrm{loc}}(L)$ and $\mathrm{Var}_{\mathrm{glob}}(\kappa)$
remain lower than NeuralFur's on all five animals in the main protocol.

\begin{table*}[t]
\centering
\caption{NeuralFur's ground-truth-free consistency metrics (lower is better) for the released NeuralFur grooms and ours from
12 views, without the 3D direction, and from a single image: 100K random strands, mean over 3 sampling seeds, 32 points per strand
by arc length. Seed standard deviations are below $5\%$ of the value ($10\%$ for $\kappa_{\max}$). Bold: in our rows, values lower
than NeuralFur's by more than three combined seed standard deviations; in NeuralFur's rows, values lower than ours from 12 views
by that margin. $^\dagger$: the conclusion against NeuralFur changes under at least one of two other resamplings applied to both
grooms. NeuralFur's lengths are constant within each body part, which raises its $\sigma_{\mathrm{loc}}(L)$ at part boundaries,
while ours are smoothed across neighboring patches; CD, in squared scene units and comparable only within an animal, is measured
against the NeuS surface that NeuralFur's training fits.}
\label{S:tab:sconsist}
\small
\setlength{\tabcolsep}{4pt}
\begin{tabular}{@{}llccccccc@{}}
\toprule
 & & $\sigma_{\mathrm{loc}}(L)$ & $\mathrm{Var}_{\mathrm{glob}}(\kappa)$ & $\mathrm{Var}_{\mathrm{loc}}(\kappa)$ & $\kappa_{\max}$ & $\mathrm{Var}_{\mathrm{loc}}(\mathrm{dir})$ & $\mathrm{Var}^{\mathrm{first}}_{\mathrm{loc}}(\mathrm{dir})$ & CD \\
Animal & Groom & (cm) & ($10^{-3}$\,rad$^2$) & ($10^{-3}$\,rad$^2$) & (rad) & ($10^{-2}$) & ($10^{-2}$) & ($10^{-4}$) \\
\midrule
Beagle & NeuralFur & 0.102 & 4.46 & 1.98 & 2.77 & 4.44 & 4.74 & 2.10 \\
 & Ours, 12 views & \textbf{0.027} & \textbf{1.45} & \textbf{1.10}$^\dagger$ & 3.06$^\dagger$ & \textbf{2.45} & \textbf{1.90} & \textbf{1.77} \\
 & \quad no 3D direction & \textbf{0.027} & \textbf{1.55} & \textbf{1.33}$^\dagger$ & 3.10$^\dagger$ & \textbf{2.17} & \textbf{1.90} & \textbf{1.74} \\
 & Ours, 1 image & \textbf{0.037} & \textbf{2.25} & 2.25$^\dagger$ & 3.12$^\dagger$ & \textbf{2.82} & \textbf{2.50} & \textbf{1.82} \\
\addlinespace[2pt]
Cat & NeuralFur & 0.046 & 3.08 & \textbf{0.61} & \textbf{2.46} & 2.67 & 3.01 & \textbf{3.54} \\
 & Ours, 12 views & \textbf{0.026} & \textbf{1.33} & 0.73$^\dagger$ & 3.07 & 2.64 & \textbf{2.45}$^\dagger$ & 7.51 \\
 & \quad no 3D direction & \textbf{0.027} & \textbf{1.34} & 0.86$^\dagger$ & 3.07 & 2.63 & \textbf{2.45}$^\dagger$ & 6.49 \\
 & Ours, 1 image & \textbf{0.027} & \textbf{2.31} & 1.84 & 3.12 & 3.15 & 2.88$^\dagger$ & 6.39 \\
\addlinespace[2pt]
Fox & NeuralFur & 0.213 & 27.30 & 5.48 & \textbf{3.04} & \textbf{2.68} & 3.39 & \textbf{1.79} \\
 & Ours, 12 views & \textbf{0.098} & \textbf{2.41} & \textbf{1.94}$^\dagger$ & 3.12$^\dagger$ & 3.07 & \textbf{1.89} & 2.01 \\
 & \quad no 3D direction & \textbf{0.109} & \textbf{2.41} & \textbf{2.12}$^\dagger$ & 3.12$^\dagger$ & \textbf{2.03} & \textbf{1.89} & \textbf{1.52} \\
 & Ours, 1 image & \textbf{0.125} & \textbf{3.06} & \textbf{3.02}$^\dagger$ & 3.13$^\dagger$ & \textbf{2.44} & \textbf{2.34} & 2.06 \\
\addlinespace[2pt]
Panda & NeuralFur & 0.291 & 6.73 & \textbf{1.72} & 2.93 & \textbf{3.02} & \textbf{3.70} & 2.58 \\
 & Ours, 12 views & \textbf{0.169} & \textbf{2.77}$^\dagger$ & 2.79$^\dagger$ & 3.13 & 4.20 & 4.37 & \textbf{1.83} \\
 & \quad no 3D direction & \textbf{0.163} & \textbf{3.33}$^\dagger$ & 3.75 & 3.13 & 4.18 & 4.37 & \textbf{2.11} \\
 & Ours, 1 image & \textbf{0.169} & \textbf{3.77}$^\dagger$ & 4.25 & 3.13 & 3.83 & 3.67$^\dagger$ & \textbf{2.31} \\
\addlinespace[2pt]
White tiger & NeuralFur & 0.358 & 8.89 & 1.87 & 2.62 & 2.85 & 3.31 & 2.06 \\
 & Ours, 12 views & \textbf{0.106} & \textbf{2.00} & \textbf{1.63}$^\dagger$ & 3.09$^\dagger$ & \textbf{2.11} & \textbf{2.18} & \textbf{1.73} \\
 & \quad no 3D direction & \textbf{0.107} & \textbf{1.99} & \textbf{1.73}$^\dagger$ & 3.09$^\dagger$ & \textbf{1.94} & \textbf{2.18} & \textbf{1.60} \\
 & Ours, 1 image & \textbf{0.161} & \textbf{3.13} & 3.15 & 3.11$^\dagger$ & \textbf{2.56} & \textbf{2.72}$^\dagger$ & 2.17 \\
\bottomrule
\end{tabular}
\end{table*}

\paragraph{Seams.} The main paper reports length seams and direction seams separately (length ratio above $1.5$, or direction
change above $45^\circ$, among the $10$ nearest roots at equal root density; ours subsampled to NeuralFur's root density, mean of
three subsampling seeds). Share of roots, NeuralFur / ours, on the beagle, the cat, the fox, the panda, and the white tiger:
length seams $2.4$ / $0.04$, $2.2$ / $0.02$, $2.2$ / $0.06$, $1.3$ / $1.0$, and $2.2$ / $0.06\%$; direction seams $2.5$ / $1.1$,
$1.4$ / $1.5$, $1.4$ / $2.4$, $1.3$ / $2.4$, and $1.2$ / $1.1\%$; either kind $4.8$ / $1.2$, $3.6$ / $1.5$, $3.6$ / $2.5$,
$2.5$ / $3.3$, and $3.3$ / $1.1\%$. Every released NeuralFur strand has the length of its body part times the scene scale. The parting on the
shoulder of NeuralFur's beagle (main paper, Figs.~3 and~4) lies inside a single NeuralFur part, not at a part boundary.

\section{Synthetic benchmark}\label{S:sec:ssynth}
Table~\ref{S:tab:ssynth_full} is the full version of Table~3 of the main paper, with the variant with one shape per body part, the
F-score at 2\,mm, and the per-body counts. Table~\ref{S:tab:sprf} adds the precision, recall, and F-score between strand points
with directions, the scores that NeuralFur reports on its own synthetic tiger (which is not released), with thresholds in mm
instead of cm; they are means over the ten bodies and three random draws of 100K strands (32 points each) on each side, for
which the ground truth against a second draw of itself reaches F-scores of $90.3$\,/\,$98.5$\,/\,$99.6$ at the three thresholds.

Row A grows one canonical swatch of the flat-patch model that initializes our prior (Sec.~\ref{S:sec:simpl}) over the body, with its own roots, radii, and fit; it
leaves the interior length to regularization and lays long, fluffy coats flat. Rows B--F share the roots and the image flow,
and each row after B changes one factor: B and C keep the root, length, and azimuth of every strand of E but give it the
prior's median shape over the whole body (B) or over its body part (C); E samples the prior at every location, before any
image correction; F adds the image fit; D is E without skin geometry (one diffusion seed per row). Of the $1.86$\,mm by which
the Chamfer distance falls from A to F ($3.62$ to $1.76$\,mm), $1.38$ come from A to B, which is not a single factor (A
differs in its model, roots, lengths, and fit); the single-factor steps are smaller, $0.22$ from one shape to the prior
sampled at every location (B to E) and $0.26$ from the image fit (E to F). One shape per part (C) changes little, whereas
sampling at every location (E) lowers the lift error from $0.162$ to $0.124$ on all ten bodies. At this stage, the same model without skin geometry (D) has a lift error of $0.155$ and a shape error of $0.123$
instead of $0.110$, again worse on all ten bodies, while length does not improve with geometry ($0.260$ vs.\ $0.256$); after
the image fit, geometry still lowers lift ($0.141$ to $0.115$) and shape ($0.119$ to $0.108$) on all ten bodies.

The two parts of the image fit act differently. The length correction at the silhouette alone lowers the Chamfer distance on
all ten bodies ($2.02$ to $1.76$\,mm) and the length error on six ($0.260$ to $0.235$). The bending toward $\mathbf{d}$ acts
on the lift error (mean $0.124$ to $0.115$). Split after the fact by the ground-truth lift ratio, and counting the five
held-out bodies below, it lowers the error by $0.02$--$0.05$ on six of the ten bodies whose ratio exceeds $0.25$, leaves the
other four unchanged (within $0.002$), and raises it by $0.002$--$0.014$ on the five flattest bodies. The point-based scores of Table~\ref{S:tab:sprf} order the rows the same way: the full pipeline is highest
in eight of nine entries (E has the higher precision at the loosest threshold), the image fit mainly raises recall ($43.7$ to
$48.7$ at 2\,mm and $20^\circ$), and one shape per part (C) again brings nothing over one shape (B).

\paragraph{Held-out bodies.} The fit configuration was checked against the ten bodies above (Sec.~\ref{S:sec:simpl}), so row F is
not a held-out result for them. We therefore generated five further bodies after the configuration was frozen, with the same
generator and settings; their identifiers were fixed before any result, and every step was run once with the frozen pipeline
(Table~\ref{S:tab:sholdout}). The image fit lowers the Chamfer distance on all five ($2.46$ to $2.07$\,mm), as does the
silhouette correction alone; the length error falls on three bodies and rises on two. The bending lowers the lift error on
four bodies (on one of them by less than $0.001$) and raises it by $0.014$ on the flattest one; on one body it raises the
Chamfer distance by $0.11$\,mm. The sample is small: five bodies, three of them with fluffy double coats, from the same
generator as the training data.

\begin{table}[h]
\centering
\caption{Five held-out synthetic bodies, generated after the fit configuration was frozen (means over bodies; CD in mm).
Superscripts: bodies, of five, on which the row is better than E; $=$: equal by construction.}
\label{S:tab:sholdout}
\footnotesize
\setlength{\tabcolsep}{3.2pt}
\begin{tabular}{@{}lcccc@{}}
\toprule
Variant & Len.$\downarrow$ & Lift$\downarrow$ & Shape$\downarrow$ & CD$\downarrow$ \\
\midrule
E, prior per location & 0.194 & 0.138 & 0.143 & 2.46 \\
E + 3D direction & 0.194$^{=}$ & 0.123$^{4}$ & 0.138$^{4}$ & 2.42$^{4}$ \\
E + silhouette length & 0.189$^{3}$ & 0.138$^{=}$ & 0.143$^{=}$ & 2.10$^{5}$ \\
F, E + image fit (ours) & \textbf{0.185}$^{3}$ & \textbf{0.123}$^{4}$ & \textbf{0.138}$^{4}$ & \textbf{2.07}$^{5}$ \\
\bottomrule
\end{tabular}
\end{table}

\begin{table}[h]
\centering
\caption{Where the gain comes from, on ten held-out synthetic bodies with ground-truth strands (means over bodies, one
sampling seed per row; CD in mm, F at 2\,mm). A grows one canonical swatch of the flat-patch model that initializes our prior, with its own roots, radii, and fit. B--F share
roots and image flow, and from B on each row changes one factor: B and C keep each strand of E (root, length, azimuth) but give
it the prior's median shape over the body or over its ground-truth part; E samples the prior at every location, before any
image correction; F adds the 3D direction and the length at the silhouette. Superscripts: bodies (of 10) better than the row
above ($=$: same lengths by construction). D is E without skin geometry; its superscripts count the bodies on which E is
better than D.}
\label{S:tab:ssynth_full}
\footnotesize
\setlength{\tabcolsep}{1.6pt}
\begin{tabular}{@{}l@{\hspace{3pt}}lccccc@{}}
\toprule
& Variant & Len.$\downarrow$ & Lift$\downarrow$ & Shape$\downarrow$ & CD$\downarrow$ & F$\uparrow$ \\
\midrule
A & One canonical swatch & 0.741 & 0.228 & 0.172 & 3.62 & 0.516 \\
B & Prior, one shape & 0.260$^{10}$ & 0.170$^{9}$ & 0.128$^{9}$ & 2.24$^{10}$ & 0.726$^{10}$ \\
C & Prior, one per part & 0.260$^{=}$ & 0.162$^{7}$ & 0.125$^{7}$ & 2.22$^{6}$ & 0.726$^{3}$ \\
E & Prior per location & 0.260$^{=}$ & 0.124$^{10}$ & 0.110$^{9}$ & 2.02$^{8}$ & 0.734$^{7}$ \\
F & E + image fit (ours) & \textbf{0.231}$^{7}$ & \textbf{0.115}$^{4}$ & \textbf{0.108}$^{6}$ & \textbf{1.76}$^{8}$ & \textbf{0.756}$^{6}$ \\
\midrule
D & E without geometry & 0.256$^{2}$ & 0.155$^{10}$ & 0.123$^{10}$ & 2.06$^{7}$ & 0.731$^{8}$ \\
\bottomrule
\end{tabular}
\end{table}

\begin{table}[h]
\centering
\caption{Precision, recall, and F-score (\%) between strand points with directions on the ten synthetic bodies (thresholds
in mm\,/\,degrees; rows as in Table~\ref{S:tab:ssynth_full}; mean over bodies and three random draws of 100K strands).}
\label{S:tab:sprf}
\footnotesize
\setlength{\tabcolsep}{2.1pt}
\resizebox{\columnwidth}{!}{%
\begin{tabular}{@{}l@{\hspace{3pt}}l ccc ccc ccc@{}}
\toprule
& & \multicolumn{3}{c}{Precision$\uparrow$} & \multicolumn{3}{c}{Recall$\uparrow$} & \multicolumn{3}{c}{F-score$\uparrow$} \\
\cmidrule(lr){3-5}\cmidrule(lr){6-8}\cmidrule(l){9-11}
& & 2/20 & 3/30 & 4/40 & 2/20 & 3/30 & 4/40 & 2/20 & 3/30 & 4/40 \\
\midrule
A & One canonical swatch & 33.9 & 54.7 & 65.2 & 16.0 & 30.7 & 40.6 & 20.4 & 36.9 & 47.6 \\
B & Prior, one shape & 62.8 & 85.2 & 93.2 & 38.4 & 59.3 & 72.3 & 46.3 & 68.7 & 80.6 \\
C & Prior, one per part & 62.9 & 85.1 & 92.8 & 38.4 & 59.0 & 72.2 & 46.3 & 68.4 & 80.4 \\
E & Prior per location & 64.3 & 87.0 & \textbf{94.4} & 43.7 & 66.0 & 78.8 & 51.1 & 74.1 & 85.3 \\
F & E + image fit (ours) & \textbf{67.4} & \textbf{87.5} & 94.0 & \textbf{48.7} & \textbf{71.7} & \textbf{84.0} & \textbf{55.8} & \textbf{78.2} & \textbf{88.5} \\
\midrule
D & E without geometry & 61.8 & 84.8 & 93.2 & 41.7 & 64.3 & 77.6 & 49.0 & 72.3 & 84.1 \\
\bottomrule
\end{tabular}}
\end{table}

\section{Curved-patch test by body part}\label{S:sec:scurved}
\begin{table*}[t]
\centering
\caption{Median strand-shape error on the $1{,}280$ curved test patches by body part and by curvature quintile (Q1--Q5: $\kappa_{\max}$ times patch width $<0.68$, $0.68$--$1.03$, $1.03$--$1.74$, $1.74$--$2.72$, $\geq2.72$). $\Delta$: ours vs.\ no geometry in percent, with a 95\% CI from resampling bodies (not shown for fewer than 20 patches). Seed: $\Delta$ for evaluation seed 1. Wins: held-out bodies on which ours has the lower median. Evaluation seed 0; 10 Heun steps, CFG 1.5.}
\label{S:tab:curved_parts}
\footnotesize
\setlength{\tabcolsep}{2.6pt}
\begin{tabular}{@{}lrccccccc@{}}
\toprule
Region & $n$ & Proc. & No geo. & Ours & $\Delta$\,\% & 95\% CI & Seed 1 & Wins \\
\midrule
\multicolumn{9}{@{}l}{\emph{Torso}} \\
\;Back & 62 & 0.177 & 0.155 & \textbf{0.140} & $-9$ & $[-15, 3]$ & $-5$ & 4/10 \\
\;Belly & 62 & 0.269 & 0.198 & \textbf{0.146} & $-26$ & $[-31, -19]$ & $-25$ & 10/10 \\
\;Chest & 5 & 0.238 & 0.224 & \textbf{0.185} & $-18$ & -- & $-7$ & 3/3 \\
\;Flank & 102 & 0.208 & 0.143 & \textbf{0.141} & $-1$ & $[-10, 7]$ & $-3$ & 8/10 \\
\;Neck & 1 & \textbf{0.262} & 0.292 & 0.272 & $-7$ & -- & $-4$ & 1/1 \\
\;Rump & 47 & 0.210 & 0.160 & \textbf{0.139} & $-13$ & $[-20, 11]$ & $-9$ & 6/10 \\
\;Shoulder & 17 & 0.204 & 0.155 & \textbf{0.149} & $-4$ & -- & $-11$ & 7/9 \\
\;Thigh & 24 & 0.290 & 0.289 & \textbf{0.212} & $-27$ & $[-41, 6]$ & $-23$ & 8/9 \\
\multicolumn{9}{@{}l}{\emph{Head}} \\
\;Head & 233 & 0.271 & 0.241 & \textbf{0.203} & $-16$ & $[-20, -10]$ & $-8$ & 10/10 \\
\;Muzzle & 87 & 0.317 & 0.319 & \textbf{0.278} & $-13$ & $[-19, 2]$ & $-9$ & 8/10 \\
\;Ears & 63 & \textbf{0.349} & 0.392 & 0.403 & $+3$ & $[-9, 10]$ & $+2$ & 5/10 \\
\bottomrule
\end{tabular}\hfill
\begin{tabular}{@{}lrccccccc@{}}
\toprule
Region & $n$ & Proc. & No geo. & Ours & $\Delta$\,\% & 95\% CI & Seed 1 & Wins \\
\midrule
\multicolumn{9}{@{}l}{\emph{Thin}} \\
\;Front leg & 178 & 0.164 & 0.146 & \textbf{0.139} & $-5$ & $[-7, 1]$ & $-3$ & 9/10 \\
\;Hind leg & 221 & 0.163 & 0.144 & \textbf{0.136} & $-5$ & $[-10, -3]$ & $-7$ & 10/10 \\
\;Front paw & 50 & \textbf{0.234} & 0.237 & 0.241 & $+2$ & $[-5, 10]$ & $-3$ & 6/10 \\
\;Hind paw & 38 & 0.245 & 0.212 & \textbf{0.199} & $-6$ & $[-12, 2]$ & $-8$ & 8/10 \\
\;Tail & 62 & 0.304 & 0.292 & \textbf{0.247} & $-15$ & $[-31, -5]$ & $-10$ & 9/10 \\
\;Tail base & 28 & 0.293 & 0.296 & \textbf{0.242} & $-18$ & $[-22, 1]$ & $-6$ & 7/8 \\
\midrule
\multicolumn{9}{@{}l}{\emph{Curvature quintile}} \\
\;Q1 & 256 & 0.212 & 0.159 & \textbf{0.147} & $-8$ & $[-14, 1]$ & $-7$ & 9/10 \\
\;Q2 & 256 & 0.214 & 0.176 & \textbf{0.160} & $-10$ & $[-14, -5]$ & $-10$ & 9/10 \\
\;Q3 & 255 & 0.205 & 0.175 & \textbf{0.168} & $-4$ & $[-13, 1]$ & $-8$ & 8/10 \\
\;Q4 & 257 & 0.223 & 0.191 & \textbf{0.172} & $-10$ & $[-16, -4]$ & $-5$ & 9/10 \\
\;Q5 & 256 & 0.264 & 0.278 & \textbf{0.251} & $-10$ & $[-17, -5]$ & $-12$ & 9/10 \\
\midrule
All & 1280 & 0.220 & 0.186 & \textbf{0.169} & $-9$ & $[-12, -4]$ & $-9$ & 8/10 \\
\bottomrule
\end{tabular}
\end{table*}

\begin{figure}[h]
\centering
\includegraphics[width=\columnwidth]{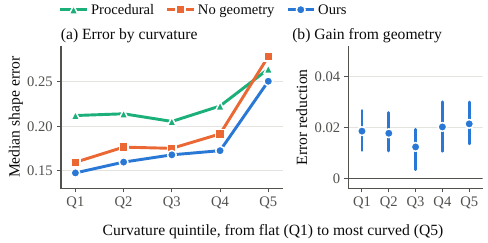}
\caption{The $1{,}280$ curved test patches by curvature quintile ($\kappa_{\max}$ times patch width; edges $0.68$, $1.03$, $1.74$,
$2.72$). (a) Median strand-shape error, evaluation seed 0 as in Table~4 of the main paper. (b) Mean paired reduction of this
error from No geometry to ours on the same patches (both seeds), with $95\%$ CIs over the ten held-out bodies; it excludes
zero in every quintile.}
\label{S:fig:scurved}
\end{figure}

Fig.~\ref{S:fig:scurved} plots the shape error by curvature quintile.
\begin{figure*}[t]
\centering
\includegraphics[width=\textwidth]{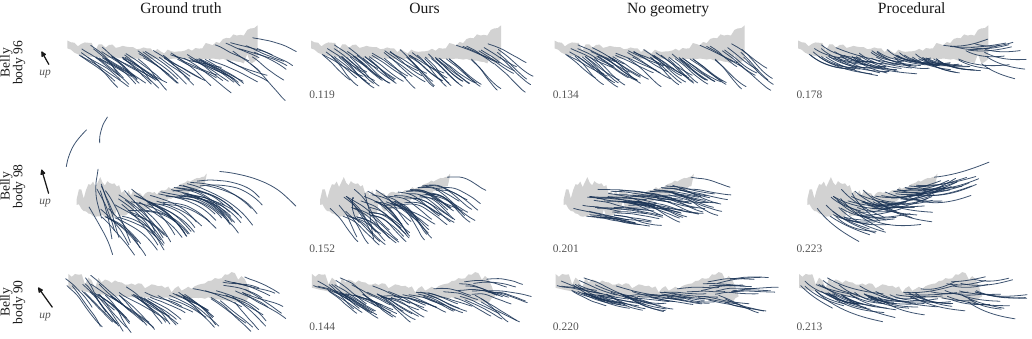}
\caption{Belly patches of three held-out bodies in side view (skin in gray, above the fur; arrow: world up): ground truth, our
prior, the same network without skin geometry, and procedural growth. The patches lie at the first quartile, the median, and
the third quartile of our gain over No geometry; numbers: shape error.}
\label{S:fig:sfans}
\end{figure*}

Fig.~\ref{S:fig:sfans} shows the strands themselves on three belly patches, chosen by rule: the $62$ belly patches are ranked by
the gain of our prior over the network without geometry in shape error (evaluation seed 0), and the patches at the first
quartile, the median, and the third quartile are taken, each from a different body. On two of the three, the ground-truth fur
hangs away from the skin and ours follows it, though less far, whereas without geometry and with procedural growth the fur lies
along the skin; on the first-quartile patch the two networks look alike.

Table~\ref{S:tab:curved_parts} breaks the curved-patch test of the main paper (Table~4) down by body part and curvature
quintile. Each of the $1{,}280$ test patches ($64$ per groom, two grooms on each of the ten held-out bodies) is compared with $64$
ground-truth strands drawn from its texels; the two evaluation seeds redraw these strands and the sampling noise. Both
networks use the deployed sampler ($10$ Heun steps, CFG $1.5$); all three arms use the image features of the four views stored
with each patch (cached in advance) and the coat parameters predicted by our coat head. The procedural arm
grows strands from these parameters without collision handling. The model without geometry shares our fuser and coat head; both
denoisers were trained with the same protocol and selected on the validation bodies (best checkpoint at iteration $16{,}000$ for
ours, at $8{,}000$ for the model without geometry, whose training stopped early at $16{,}000$). Confidence intervals resample the
ten bodies $10{,}000$ times with replacement, with each draw shared by all arms and seeds.

The median gain over the model without geometry is significant on the belly, the hind legs, the tail, and the head. On the
thigh and the tail base, the interval of the median change includes zero, while the paired mean difference over patches does
not ($-0.044$, CI $[-0.084,-0.021]$, and $-0.035$, CI $[-0.049,-0.018]$); on the tail it is the reverse (paired mean
$-0.026$, CI $[-0.061,0.005]$). Likewise by curvature quintile: the interval of the median change includes zero on Q1 and Q3,
whereas the paired mean difference, which the main paper reports, excludes zero on all five quintiles (from $-0.012$ on Q3 to
$-0.021$ on Q5). The ears show no improvement ($+3\%$, CI $[-9,10]\%$),
and the change on the front paws is not measurable ($+2\%$ for seed 0, $-3\%$ for seed 1). On the most curved fifth, the raw
samples of both networks put more points under the skin (mean over patches: ours $5.3\%$, no geometry $7.5\%$, procedural
$0.8\%$), and neither network beats procedural growth in azimuth (medians $21.3^\circ$ and $21.5^\circ$ vs.\ $18.9^\circ$; the
intervals of the differences include zero).

\section{Further qualitative comparisons}\label{S:sec:sfig}
\begin{figure*}[t]
\centering
\includegraphics[width=\textwidth]{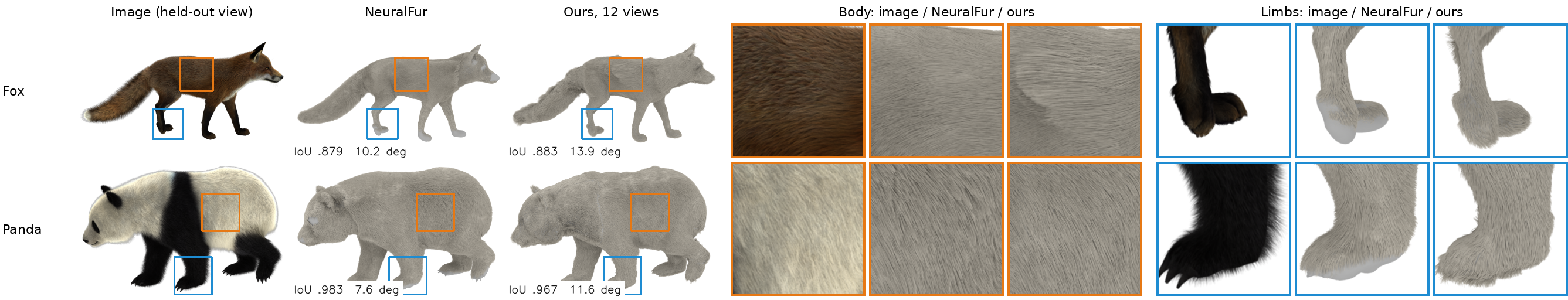}
\caption{The fox and the panda, which Figs.~3 and~4 of the main paper omit: the image, NeuralFur, and ours in one view, then a
body and a limb window in all three, as in Fig.~4 of the main paper. The image column (labeled ``held-out view'') shows a
view that is not used by our 12-view input; NeuralFur was optimized on all 36 views, including this one. The numbers are the IoU
and the 2D orientation error in degrees of this view; both grooms are rendered with 500K strands of the same radius and the same
gray material. The diagonal crease in the body window of our fox comes from a discontinuity of the image flow (main paper,
limitations).}
\label{S:fig:sfoxpanda}
\end{figure*}

\begin{figure*}[t]
\centering
\includegraphics[width=\textwidth]{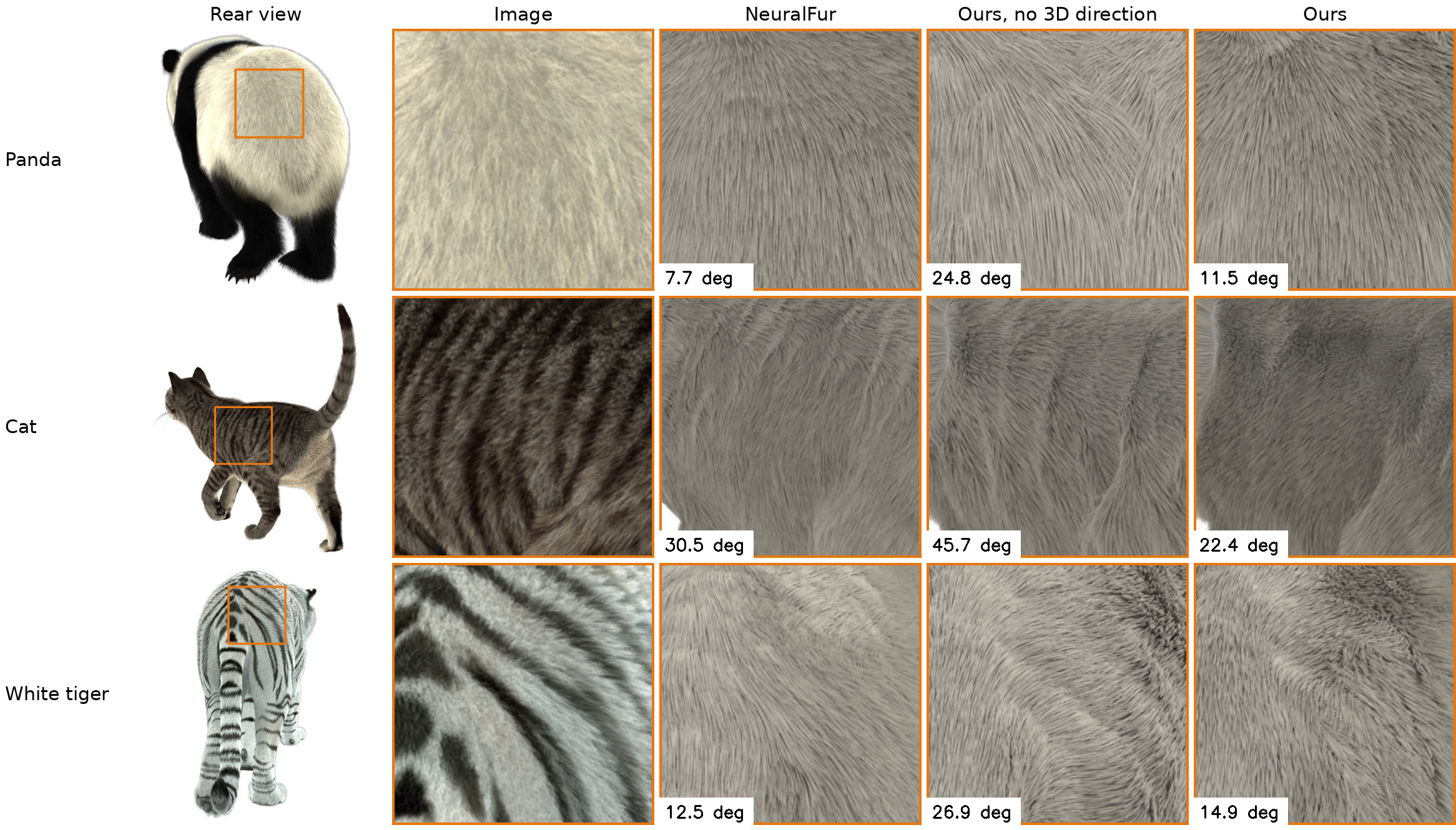}
\caption{Rear views not used by our 12-view input (NeuralFur was optimized on all 36 views) of the panda (view 0016), the cat
(0014), and the white tiger (0019): the image, NeuralFur, and ours without and with the 3D direction, rendered as in Table~1 of
the main paper; the numbers are the 2D orientation error on the body in this view.}
\label{S:fig:sdir3d}
\end{figure*}

\begin{figure*}[p]
\centering
\includegraphics[width=\textwidth,height=0.86\textheight,keepaspectratio]{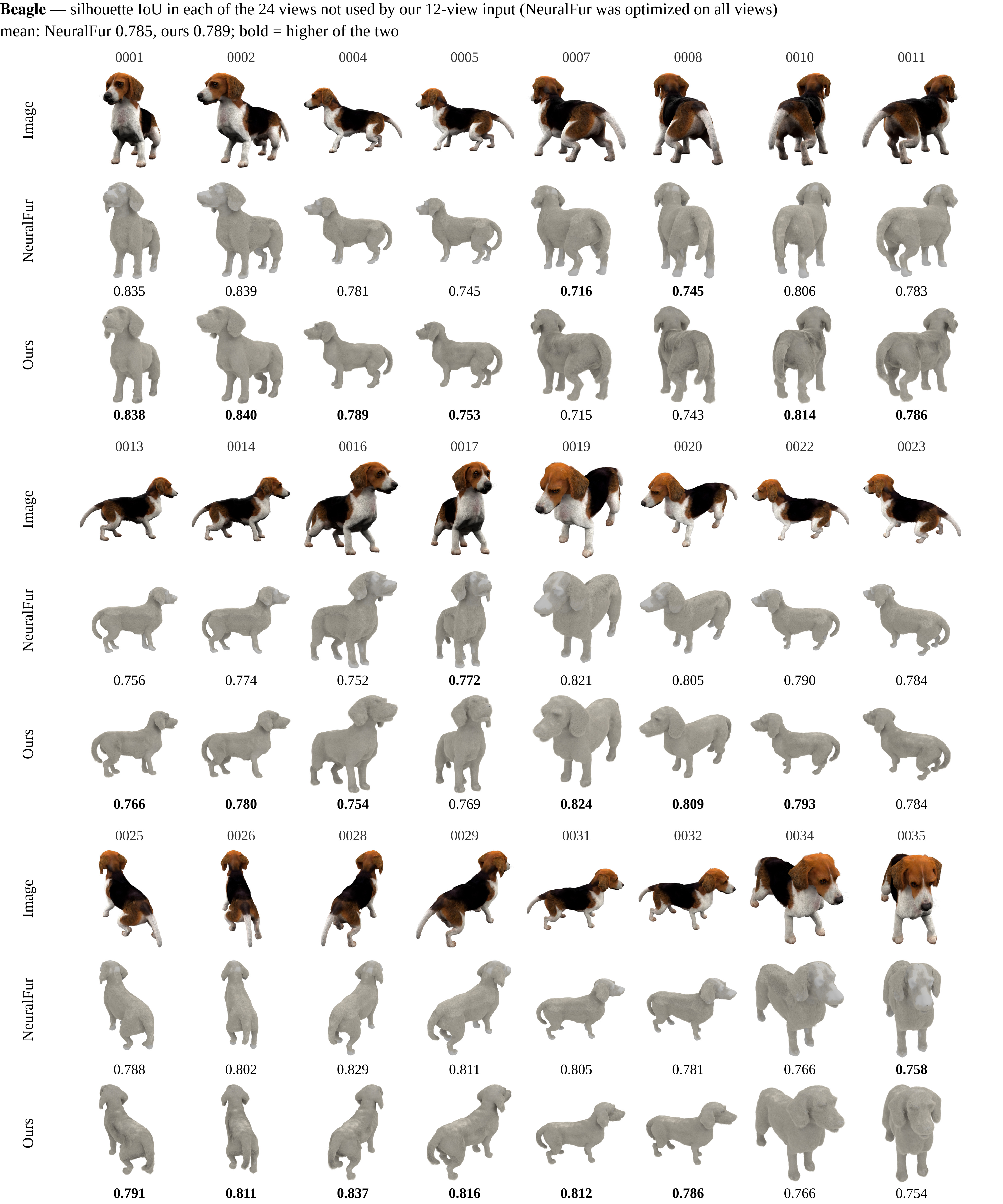}
\caption{All $24$ views of the beagle that our 12-view input does not use (NeuralFur was optimized on all $36$ views): the image,
NeuralFur's released groom, and ours from 12 views (seed 0), cropped to the same box per view and rendered as in Table~1 of the
main paper. Numbers: silhouette IoU of the view. Figs.~\ref{S:fig:soverview-cat}--\ref{S:fig:soverview-wt} show the other animals.}
\label{S:fig:soverview}
\end{figure*}

\begin{figure*}[p]
\centering
\includegraphics[width=\textwidth,height=0.86\textheight,keepaspectratio]{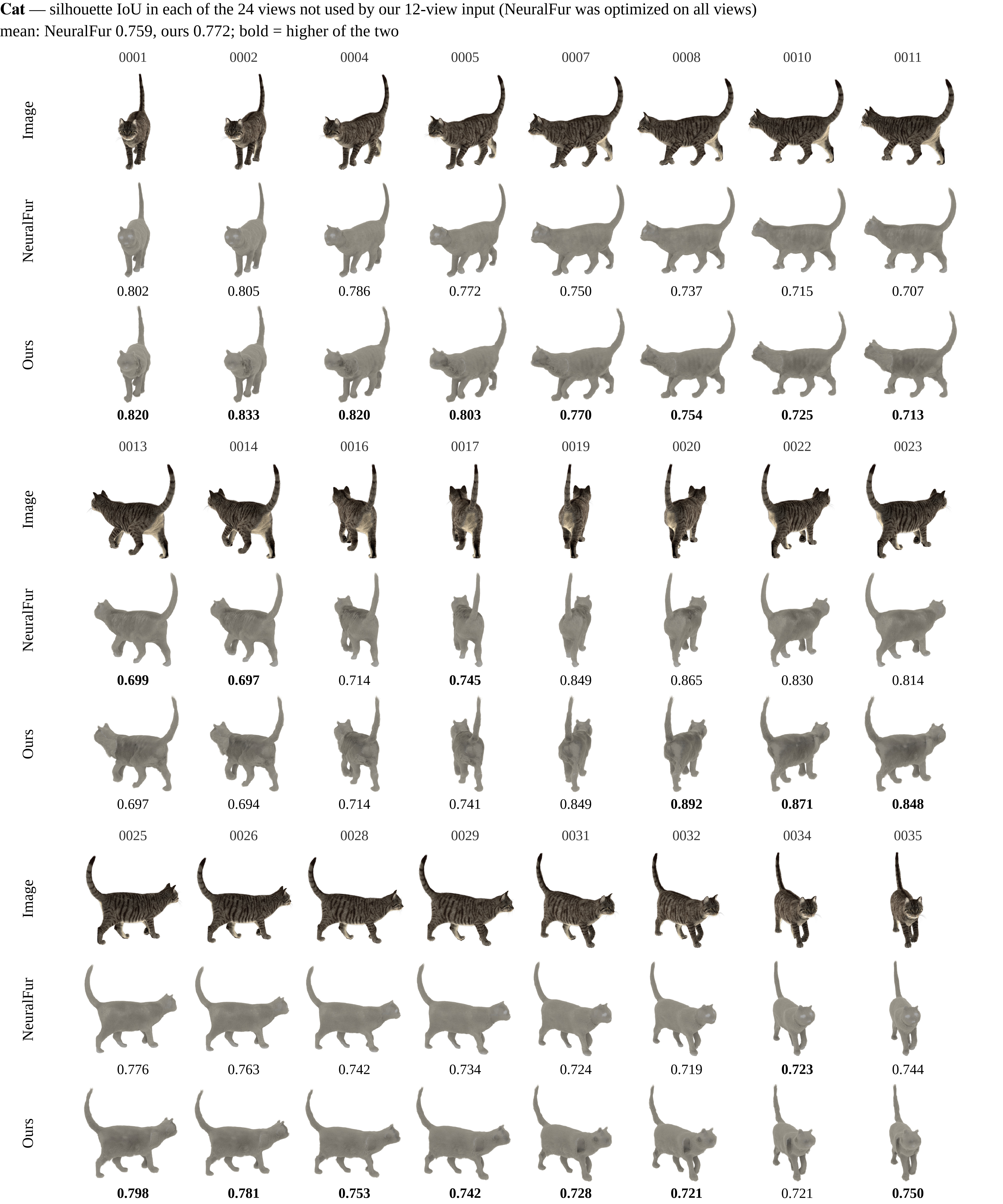}
\caption{As Fig.~\ref{S:fig:soverview}, for the cat: mean IoU $0.759$ (NeuralFur) and $0.772$ (ours); ours is higher in 20 of the 24
views.}
\label{S:fig:soverview-cat}
\end{figure*}

\begin{figure*}[p]
\centering
\includegraphics[width=\textwidth,height=0.86\textheight,keepaspectratio]{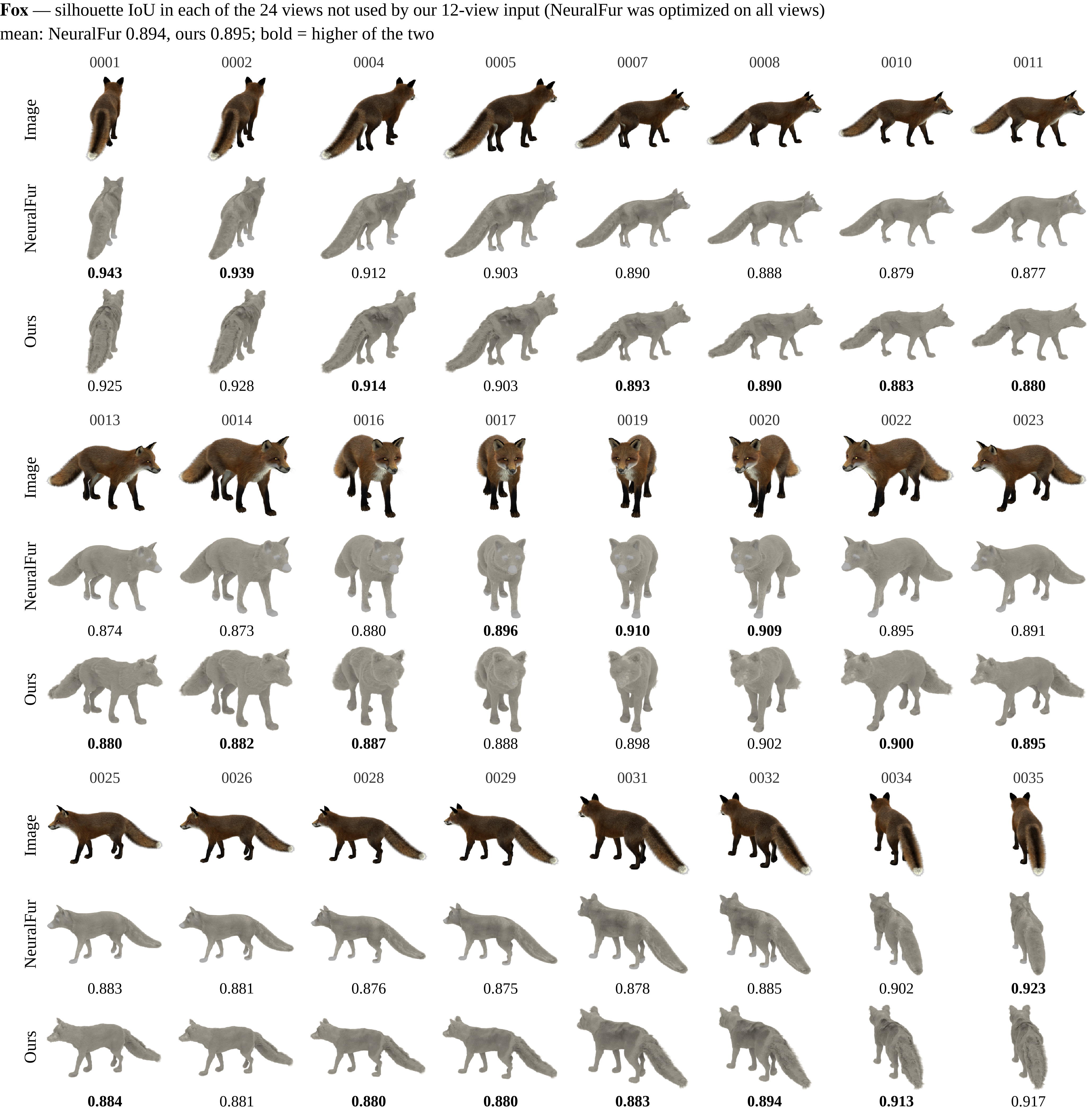}
\caption{As Fig.~\ref{S:fig:soverview}, for the fox: mean IoU $0.894$ (NeuralFur) and $0.895$ (ours); ours is higher in 18 of the 24
views.}
\label{S:fig:soverview-fox}
\end{figure*}

\begin{figure*}[p]
\centering
\includegraphics[width=\textwidth,height=0.86\textheight,keepaspectratio]{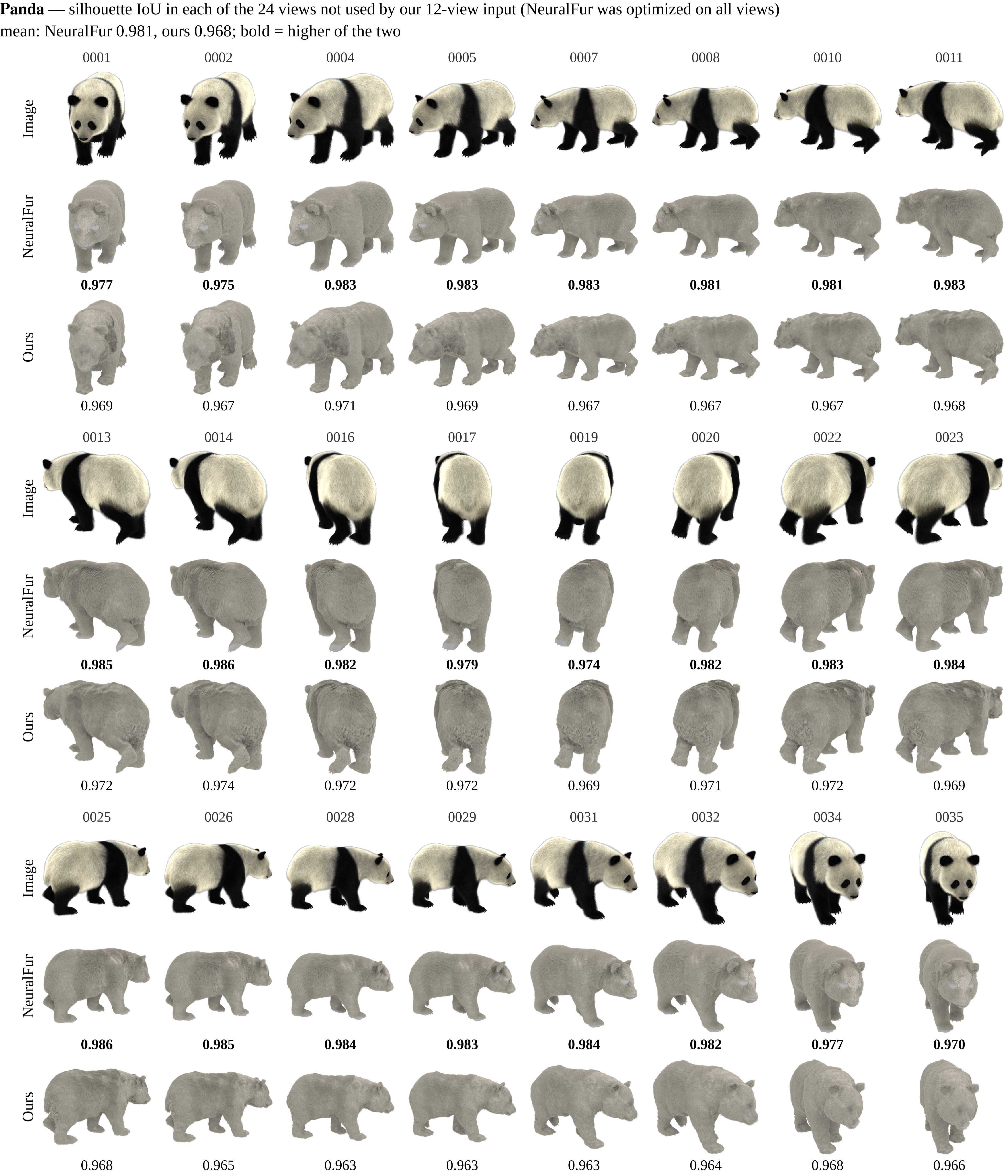}
\caption{As Fig.~\ref{S:fig:soverview}, for the panda: mean IoU $0.981$ (NeuralFur) and $0.968$ (ours); ours is higher in none of the
24 views.}
\label{S:fig:soverview-panda}
\end{figure*}

\begin{figure*}[p]
\centering
\includegraphics[width=\textwidth,height=0.86\textheight,keepaspectratio]{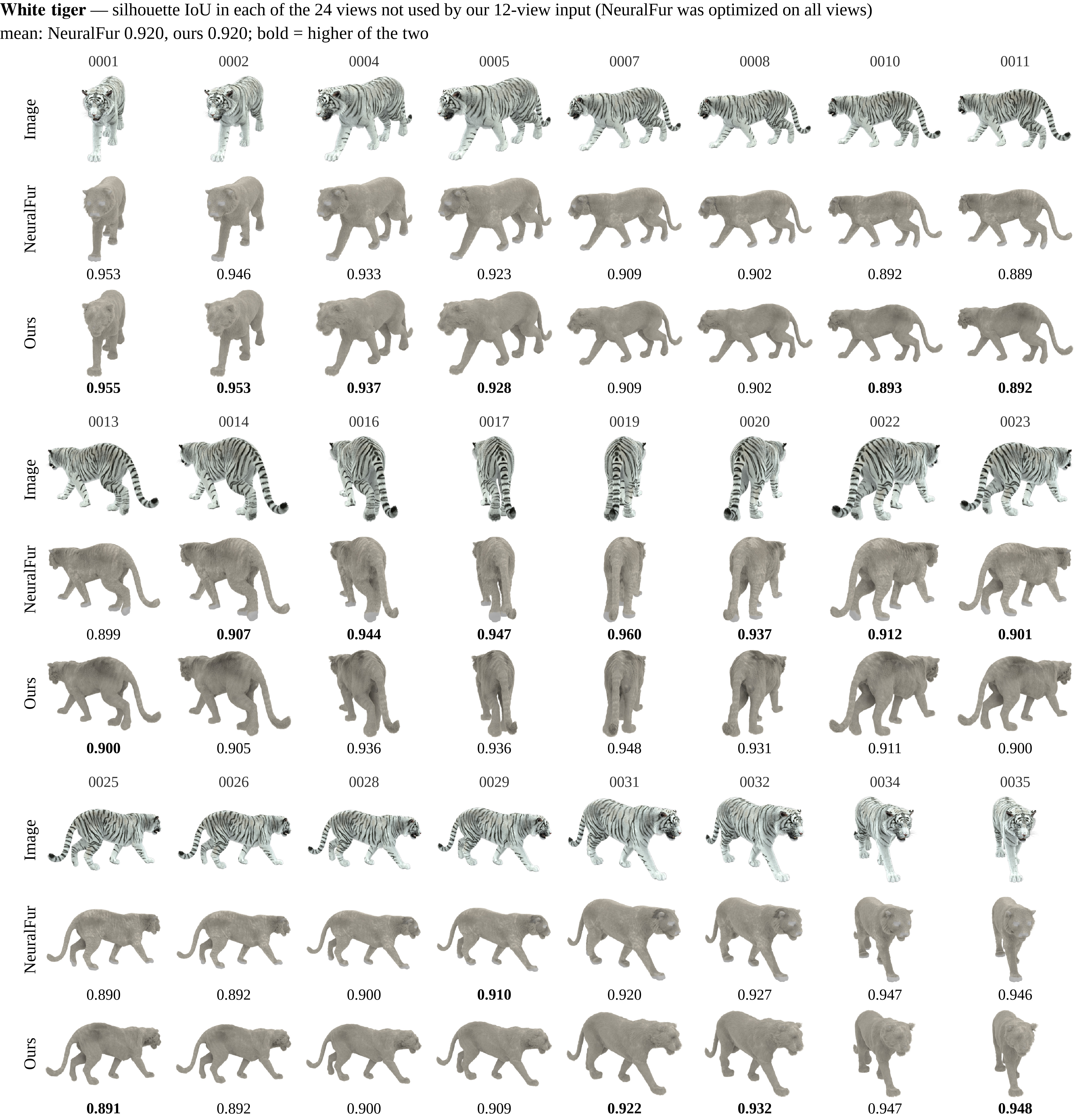}
\caption{As Fig.~\ref{S:fig:soverview}, for the white tiger: mean IoU $0.920$ (NeuralFur) and $0.920$ (ours); ours is higher in 13 of the
24 views.}
\label{S:fig:soverview-wt}
\end{figure*}

\begin{figure*}[tbp]
\centering
\includegraphics[width=\textwidth]{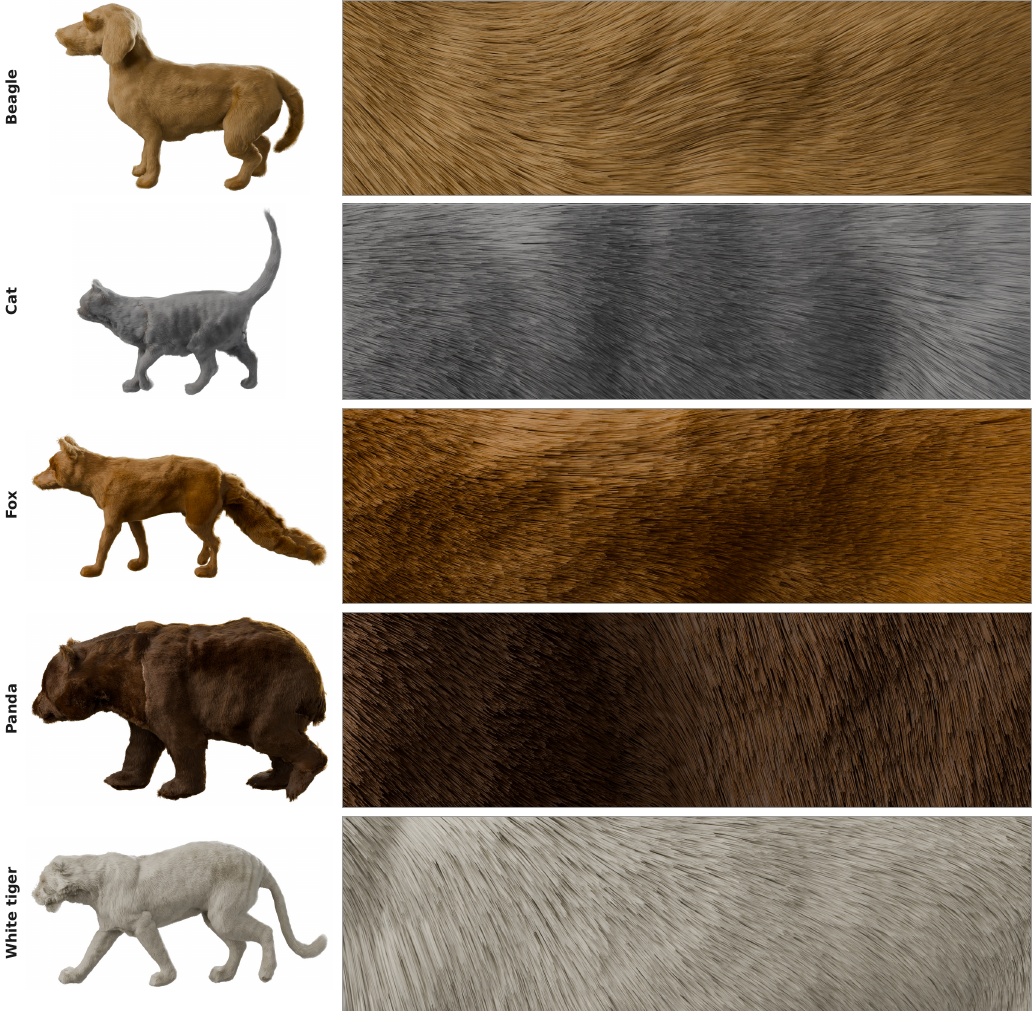}
\caption{\textbf{Fur detail of the five reconstructions.} Each coat is the final groom of the 12-view setting (1.2M strands of
32 points per animal). Left: full-body side view. Right: a torso close-up seen from the same direction, about five times closer.
The colors are \emph{not} taken from the input images: every coat is shown in one uniform display color per animal (Principled
Hair BSDF with a fixed melanin value for the beagle, fox, panda, and white tiger, flat gray for the cat; hence the uniformly brown
panda), with the same shader and lighting for all rows, so only the strand geometry differs between rows. Median strand length,
in cm through NeuralFur's metric scale as in Table~\ref{S:tab:sconsist}: beagle $0.97$, cat $0.76$, fox $2.23$, panda $3.30$, white
tiger $2.52$.}
\label{S:fig:sfurdetail}
\end{figure*}

Fig.~\ref{S:fig:sfoxpanda} shows the fox and the panda, which Figs.~3 and~4 of the main paper omit, in one view each with the
windows of Fig.~4. Fig.~\ref{S:fig:sdir3d} compares rear views of the panda, the cat, and the white tiger with and without the 3D
direction. Figs.~\ref{S:fig:soverview}--\ref{S:fig:soverview-wt} show, for each animal, all $24$ views that our $12$-view input
does not use, with the silhouette IoU of NeuralFur's groom and of ours in every view.\label{S:sec:soverview}
Fig.~\ref{S:fig:sfurdetail} shows the fur of each of the five reconstructions in detail, in one uniform display color per animal.

\end{document}